%% file: main.tex
\documentclass[10pt,twocolumn,letterpaper]{article}

\usepackage[pagenumbers]{cvpr}

\usepackage{caption}
\usepackage{graphicx}
\usepackage{amsmath,amssymb}
\usepackage{booktabs}
\usepackage{multirow}
\usepackage{xspace}
\newcommand{\ours}{\texorpdfstring{F\textsuperscript{2}Edit}{F2Edit}\xspace}

\definecolor{cvprblue}{rgb}{0.21,0.49,0.74}
\usepackage[pagebackref,breaklinks,colorlinks,allcolors=cvprblue]{hyperref}

\title{Sparsity for Streaming: Towards Real-Time Video Editing on Minimax-H3}

\definecolor{projectlink}{rgb}{0.24,0.29,0.40}
\author{%
Zhonghao Dai\textsuperscript{1,2}\quad
Yunfeng Wu\textsuperscript{1,3}\quad
Songhua Liu\textsuperscript{1,$\dagger$}\\[2pt]
\textsuperscript{1}\,\raisebox{-0.10em}{\includegraphics[height=0.92em]{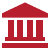}}\enspace School of Artificial Intelligence, Shanghai Jiao Tong University\\
\textsuperscript{2}\,\raisebox{-0.10em}{\includegraphics[height=0.92em]{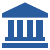}}\enspace Soochow University\\
\textsuperscript{3}\,\raisebox{-0.10em}{\includegraphics[height=0.92em]{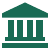}}\enspace The University of Hong Kong\\[4pt]
\href{https://pacer12321.github.io/F2Edit/}{\textcolor{projectlink}{\raisebox{-0.10em}{\includegraphics[height=0.92em]{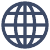}}\enspace Project Page}}%
}

\hypersetup{pdftitle={Sparsity for Streaming: Towards Real-Time Video Editing on Minimax-H3},pdfauthor={Zhonghao Dai, Yunfeng Wu, Songhua Liu}}

\begin{document}
\twocolumn[{%
\renewcommand\twocolumn[1][]{#1}%
\maketitle
\begin{center}
\captionsetup{type=figure}
\includegraphics[width=\textwidth]{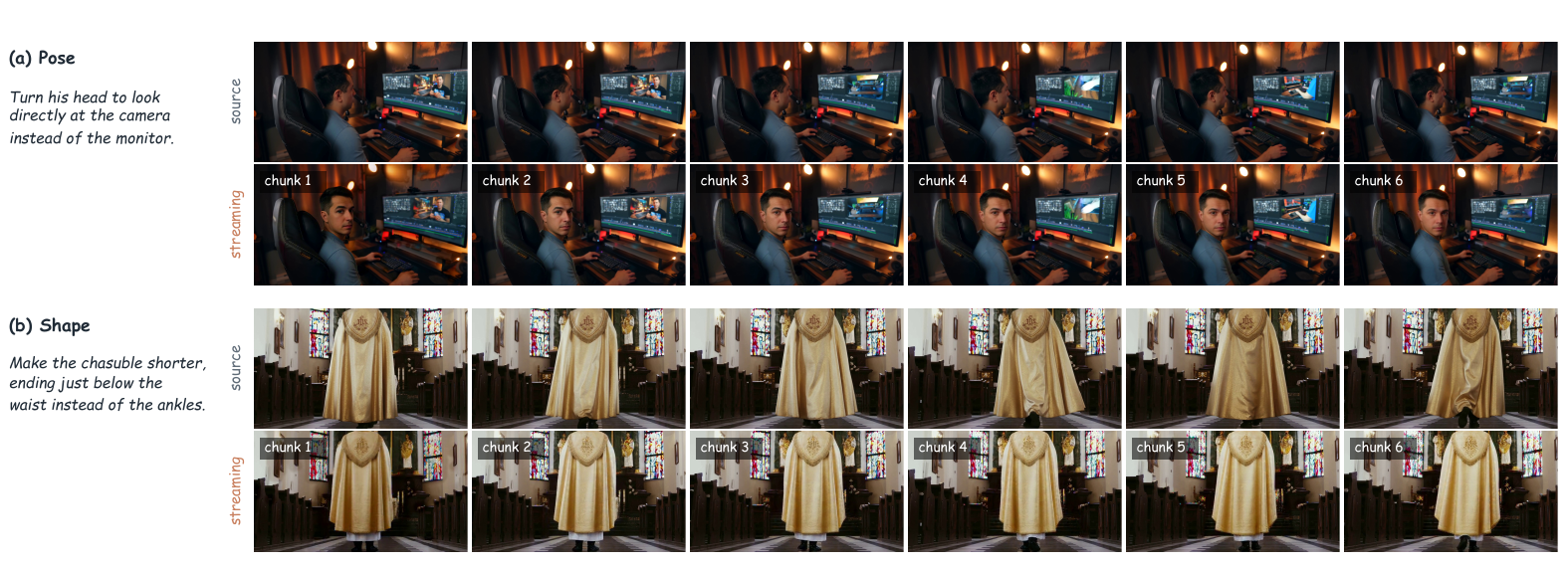}
\captionof{figure}{\textbf{Streaming structural edits with \ours} at native resolution (STI-204, \cref{sec:data}; final configuration, one seed). The source arrives in chunks of 17 frames, and each edited chunk is returned once it is denoised: the first after 5.0\,s of denoising-network (DiT) time and each further one after 4.3\,s on two A100 GPUs (medians over eight clips). (a) One frame per chunk. (b) One frame per chunk, cropped at native pixels. Selected examples.}
\label{fig:teaser}
\end{center}
\vspace{-0.6em}
}]
{\renewcommand{\thefootnote}{\fnsymbol{footnote}}\footnotetext[2]{Corresponding author (\texttt{liusonghua@sjtu.edu.cn}).}}
\input{sec/0_abstract}
\input{sec/1_intro}
\input{sec/2_related}
\input{sec/3_method}
\input{sec/4_data}
\input{sec/5_experiments}
\input{sec/6_conclusion}

{
\small
\bibliographystyle{ieeenat_fullname}
\bibliography{main}
}

\input{sec/X_suppl}
\end{document}

%% file: sec/0_abstract.tex
\begin{abstract}
Modern video generators built on multimodal diffusion transformers (MMDiTs), such as H3, rely on multimodal attention to flexibly handle text-to-video, image-to-video, and video-to-video generation within a single model.
In video editing, however, such full bidirectional attention poses two challenges: target video frames depend on future video frames, preventing streaming, and attention cost grows quadratically with video length, slowing down editing.
To address these challenges, we propose \ours, a framework toward real-time streaming video editing.
Unlike prior methods that typically add source features to target features at corresponding spatial positions, \ours at its core leverages a sparse attention mechanism, where each target frame attends only to its corresponding source frame and a bounded window of target key--value tokens.
This design achieves the best of three worlds: (1) it removes dependencies on future tokens, enabling streaming without a separate teacher-forcing or self-forcing stage; (2) it makes attention complexity linear in video length, bringing editing toward real time; and (3) attending to the entire corresponding source frame supports a wider range of edits, including changes to spatial layout.
Moreover, to further speed up editing, we introduce an edit-region head that identifies the regions to edit after the first denoising step, so that subsequent steps process only the tokens in those regions, and refine the editor by preference optimization on its own samples.
Experiments demonstrate that \ours achieves editing quality comparable to that of offline editing and, in streaming mode, runs end to end at 2.4 FPS on two A100 GPUs and 24 FPS on eight B200 GPUs.
\end{abstract}

%% file: sec/1_intro.tex
\section{Introduction}
\label{sec:intro}

\begin{figure}[t]
\centering
\includegraphics[width=\linewidth]{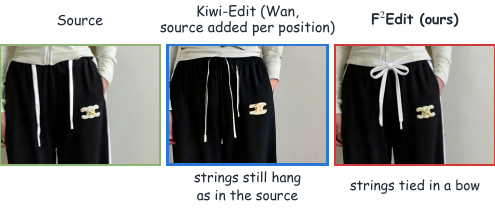}
\caption{\textbf{Position-wise source addition keeps the source layout.} For \emph{tie the two white drawstrings on the pants into a neat bow} (struct39, 1.6\,s), Kiwi-Edit~\cite{kiwiedit}, a Wan-based editor that adds encoded source latents to the target tokens, leaves the strings hanging as in the source, whereas \ours ties them into a bow. Each output is cropped at its own decoded resolution.}
\label{fig:motivation}
\end{figure}

Modern video generators built on multimodal diffusion transformers (MMDiTs), such as H3~\cite{minimax2026h3}, attend jointly over text, image and video tokens, so one model handles text-to-video, image-to-video and video-to-video generation.
Given a source video as reference and an instruction as text, the same model can also edit videos.
In editing, however, full bidirectional attention poses two challenges.
First, every target frame depends on future frames, so editing cannot start before the whole clip has arrived and cannot run on a stream.
Second, the attention cost grows quadratically with the length of the video, so editing slows down as clips get longer.

Prior methods address these challenges only in part. Recent streaming editors remove the dependence on the future with causal models, obtained in a separate distillation or causal training stage~\cite{zhao2026sanastreaming,wang2026liveedit,xiao2026joyai,hu2026sveet} or taken from an autoregressive backbone~\cite{margaryan2026aredit}. Sparse attention and feature caching reduce the cost of full attention~\cite{xi2025sparsevideogen,zhang2025sta,liu2025teacache}, but leave every target frame dependent on the whole clip. In addition, like most offline editors~\cite{jiang2025vace,bai2025ditto,kiwiedit}, streaming editors add source features to the target features at the same spatial positions.
This suits appearance edits but ties the output geometry to the source (\cref{fig:motivation}), so edits that change the spatial layout, such as a new pose or a moved object, remain hard.

We propose \ours, a framework toward real-time streaming video editing, built on the 33B H3 model.
Instead of adding source features position by position, \ours at its core uses a sparse attention mechanism: each target frame attends only to the instruction, its own source frame and a bounded window of target keys and values, namely the current and previous chunks and the first frame, while source and instruction tokens never read the target.
This design achieves the best of three worlds.
(1) It removes every dependence on future tokens: the editor is trained offline, and restricting its window to past chunks lets it stream without a separate teacher-forcing or self-forcing stage.
(2) It makes the attention cost linear in video length: the cost per chunk stays constant, and the keys and values of the instruction and of each source chunk are computed only once, which brings editing toward real time.
(3) Each target frame attends to its whole source frame,
so a target token can take content from anywhere in the frame and the edit can change the layout.

Moreover, to further speed up editing, an edit-region head identifies the region to edit after the first denoising step, so that later steps process only the tokens in that region (\cref{sec:tskip}).
Because a structural instruction admits many valid results, we also refine the editor with Diffusion-DPO~\cite{wallace2024diffusiondpo} on pairs of its own samples, which rewards any clean result, not only the reference edit (\cref{sec:train}).

Experiments show that, in streaming mode, \ours reaches the editing quality of offline editing: on independent structural edits it matches offline editing in judge score (2.47 against 2.40) and in completed edits, and on IVE-Bench~\cite{chen2025ivebench} its total score is 0.742 against 0.744 (\cref{tab:main_stream}).
Each edited chunk is returned as soon as it is denoised (\cref{fig:teaser}), at a constant cost per chunk, and the full pipeline runs end to end at 2.4 frames per second on two A100 GPUs and at 24 frames per second on eight B200 GPUs (\cref{tab:latency}). It completes 30\% more structural edits than the strongest of five recent streaming editors (\cref{fig:speed_quality}).

\noindent Our contributions are:
\begin{itemize}
\item \textbf{Sparse attention for streaming editing.} Each target frame reads its own source frame and a bounded window of target tokens, and conditions never read the target. An editor trained offline thus streams without teacher or self forcing, computes condition keys and values once, and has a constant cost per chunk.
\item \textbf{Structural edits through attention.} Reading the whole source frame instead of fusing source features position by position, together with preference refinement on the editor's own samples, supports edits that change the spatial layout.
\item \textbf{Edit-region computation.} An edit-region head restricts every denoising step after the first to the tokens of the edit.
\item \textbf{Evaluation} on an independent structural benchmark and on IVE-Bench against five streaming editors, with seam and latency analysis.
\end{itemize}

%% file: sec/2_related.tex
\section{Related Work}
\label{sec:related}

\paragraph{Instruction-based video editing.}
Building on image editors~\cite{brooks2023instructpix2pix,zhang2023magicbrush,hertz2023prompt,meng2022sdedit}, video editors use inversion and feature propagation~\cite{geyer2024tokenflow,cong2024flatten,ku2024anyv2v} or train source-conditioned models on editing triplets~\cite{cheng2024insv2v,jiang2025vace,bai2025ditto,openve2025}.
These models differ in how the source enters the generator. Wan-based editors~\cite{wan2025} such as VACE~\cite{jiang2025vace}, the Ditto-1M editor~\cite{bai2025ditto} and Kiwi-Edit~\cite{kiwiedit} add encoded source context to the target tokens, whereas in-context editors place source and target tokens in one attention sequence~\cite{minimax2026h3,liveditor,liu2026tide}.
Recent editors also scale instruction training~\cite{lucyedit,kiwiedit}, add multimodal reasoning~\cite{li2026rvedit} or propagate an edited keyframe~\cite{qu2026vincienext}.
Methods aimed at structural changes often add explicit geometric inputs, such as depth and orientation boxes~\cite{chang2026give}, pose and position priors~\cite{mishra2025vidmp3} or image guidance for shape~\cite{peruzzo2024vase}.
\ours uses the in-context form without extra geometric inputs and restricts it so that the same layout also permits exact reuse.

\paragraph{Video backbones and few-step generation.}
Diffusion transformers~\cite{peebles2023dit} and flow matching~\cite{lipman2023flow,liu2023rectified} underpin large video generators~\cite{wan2025,kong2024hunyuanvideo}.
MiniMax-H3 Ref2VA~\cite{minimax2026h3} provides the reference-conditioned backbone used here.
Distribution-matching and trajectory distillation reduce the number of denoising steps~\cite{yin2024dmd,yin2024dmd2,shaul2026pdd}, including in H3 implementations~\cite{fasth3,alibabapai2026h3acc,modeltc2026h3turbo}.
We start from a public distilled eight-step checkpoint of H3~\cite{openvdn2026} and train our source-conditioning layout and edit-region head on it.

\paragraph{Streaming video generation and editing.}
Causal video generators are distilled from bidirectional models into autoregressive students~\cite{yin2025causvid,huang2025selfforcing}, and RAVEN~\cite{lu2026raven} trains a four-step streaming adapter for MiniMax-H3.
Concurrent StreamRender-H3~\cite{lu2026streamrender} trains the same Ref2VA model with teacher and resampling forcing into a streaming renderer that, like our layout, attends to sink frames and a recent history window, but renders a single racing scene instead of editing by instruction.
StreamV2V~\cite{liang2024streamv2v} streams video-to-video translation with feature banks.
Recent streaming editors distill chunk-causal editors from bidirectional ones~\cite{zhao2026sanastreaming,wang2026liveedit,xiao2026joyai}, attach an editing branch trained on a bidirectional model to causal backbones~\cite{hu2026sveet}, or edit without training on an autoregressive backbone~\cite{margaryan2026aredit}.
\ours runs an editor trained offline in a chunk-causal way by restricting its attention windows, and since its conditions never read the target, their keys and values stay exact while streaming.

\paragraph{Preference optimization for diffusion models.}
Diffusion-DPO~\cite{wallace2024diffusiondpo} carries direct preference optimization~\cite{rafailov2023dpo} over to diffusion models, and PSO~\cite{miao2025pso} tunes timestep-distilled models on their own few-step samples. We apply Diffusion-DPO to pairs of the editor's own samples labeled by a vision-language model (VLM) checker.

\paragraph{Exact and approximate reuse.}
Sparse attention, sequence parallelism and fused kernels reduce the cost of transformer execution~\cite{xi2025sparsevideogen,zhang2025sta,li2026solattn,jacobs2023ulysses,li2024distrifusion,dao2024flashattention2,li2026solengine}. LIVEditor~\cite{liveditor} prunes in-context attention adaptively to accelerate editing, whereas the fixed sparsity of \ours is chosen so that it also removes the dependence on future frames.
Feature caching and token merging reduce computation through approximation~\cite{ma2024deepcache,selvaraju2024fora,liu2025teacache,bolya2023tomesd,chung2026seacache,haghighi2026sencache}.
For editing, SpotEdit~\cite{qin2025spotedit} and HetCache~\cite{liu2026hetcache} motivate spatially selective reuse. EditCtrl~\cite{litman2026editctrl} processes only the tokens inside a user-given inpainting mask with a light global context, and YOSE~\cite{wu2026yose} selects essential tokens for video object removal.
Our target schedule also reuses approximately, but obtains its active set from a learned head and the generated change instead of a given mask, so edited content can move beyond its source region, and we compare it with dense computation of the same model.
Exact condition caching has precedents in image control~\cite{tan2025ominicontrol2,zhang2025easycontrol}, autoregressive video~\cite{gao2025ca2vdm} and in-context conditioning~\cite{he2025fulldit2}.
For H3, Sol-H3~\cite{li2026solh3} caches reference keys and values in the original target-coupled layout, where the cache is approximate.
\ours instead enforces closure jointly over source and instruction rows, including their timestep modulation, so the keys and values of both kinds of condition are reusable exactly within our trained layout.

\paragraph{Region estimation and source preservation.}
Mask-guided diffusion blends generated content with the source~\cite{avrahami2022blended,avrahami2023blendedlatent,lugmayr2022repaint}, with regions from users, segmenters~\cite{ravi2025sam2}, prediction differences~\cite{couairon2023diffedit} or an image-editing head~\cite{cai2026editwhere}; our head selects the computed tokens and drives the composite.

%% file: sec/3_method.tex
\section{Method}
\label{sec:method}

\input{sec/fig_method}

\noindent \ours restricts attention to a sparse layout (\cref{fig:method}): each target frame reads its own source frame and a window of target tokens, and the conditions never read the target. Condition reuse is therefore exact, an edit-region head confines later steps to active target rows while stable rows are reused approximately, \cref{sec:stream} runs the same weights as a streaming editor, and \cref{sec:train} describes training for structural edits.

\subsection{Task and backbone}
\label{sec:prelim}
Given a source video and an instruction, rewritten by a VLM into a descriptive target prompt (\cref{sec:data}), we generate the edited video on the source frame grid.
We build on the reference-to-video model of MiniMax-H3 (Ref2VA)~\cite{minimax2026h3}, a 50-block diffusion transformer with a Qwen3-VL condition encoder~\cite{bai2025qwen3vl}.
The variational autoencoder (VAE) encodes the source into latent rows $\mathbf{s}$, packed with the condition tokens of the encoder, a silent audio track and the noisy target rows $\mathbf{x}_t$ into one sequence.
The flow runs from noise at $t=0$ to the clean target at $t=1$, $\mathbf{x}_t = t\,\mathbf{x}_0+(1-t)\boldsymbol{\epsilon}$, so the predicted velocity defines the clean-target estimate
\begin{equation}
\hat{\mathbf{x}}_0=\mathbf{x}_t+(1-t)\hat{\mathbf{v}}_t.
\label{eq:clean-estimate}
\end{equation}
The backbone is a public checkpoint of this model with local softmax windows plus a frame-level linear-attention branch with learned gates~\cite{openvdn2026}, distilled with distribution matching distillation (DMD)~\cite{yin2024dmd,yin2024dmd2} to eight steps on the grid $t\in\{0, 0.012, 0.027, 0.048, 0.077, 0.122, 0.2, 0.368\}$. Source rows carry a fixed timestep $t_s=0.999$.
We keep this eight-step model frozen and train a rank-64 low-rank adapter (LoRA)~\cite{hu2022lora} on the attention projections of all 50 blocks, the edit-region head of \cref{sec:tskip} and the small gate parameters of the linear branch. Training and offline inference therefore use the same eight-step network.

\subsection{Sparse attention layout}
\label{sec:layout}
Let every row carry a role $r\in\{\text{text},\text{source},\text{audio},\text{target}\}$ and a latent frame index $f$.
\ours restricts attention between the two video streams with four blocks (\cref{fig:method}). Target$\rightarrow$target (TT) uses local softmax windows, plus the linear branch in offline editing. Target$\rightarrow$source (TS) is allowed only within the same frame, $f_i=f_j$. Source$\rightarrow$target (ST) is cut, and source$\rightarrow$source (SS) uses local windows.
Source and instruction queries can read the joint source/instruction set, but cannot read target or audio keys.
Same-frame TS attention lets each target query read any source position within its frame, without a pointwise correspondence. A target token at the new position of a moved object can therefore take the object's appearance from where it was in the source, whereas adding source features position by position biases each target token toward the source content at its own position. The cost of TS attention is linear in clip length.

\paragraph{Exact source and text reuse (s-skip).}
Let $\mathcal C$ be the joint set of source and instruction rows, and let $\mathcal U$ contain the other rows, including target and audio.
With query rows and key columns ordered as $(\mathcal C,\mathcal U)$, the allowed-attention mask has the block form
\begin{equation}
\mathbf M=
\begin{bmatrix}
\mathbf M_{\mathcal C\mathcal C} & \mathbf 0\\
\mathbf M_{\mathcal U\mathcal C} & \mathbf M_{\mathcal U\mathcal U}
\end{bmatrix}.
\label{eq:condition-closure}
\end{equation}
Inference fixes source timesteps at $t_s=0.999$ and instruction timesteps at $t_{\rm text}=0$. Normalization, modulation and feed-forward (FFN) updates are row-local, and the linear-memory branch writes only to target rows.
For exact reuse, the same closure must hold for every path into $\mathcal C$, including normalization, gates and any linear-attention memory. None may depend on the evolving target or its timestep.
\paragraph{Why the cache is exact.}
Under this closure, with fixed positional encodings and masks, each layer updates the condition rows from condition rows and fixed quantities alone, so by induction over layers every condition state and its keys and values (K/V) are step-invariant. The equality holds relative to recomputation under the same closed layout, not to the unrestricted backbone.
\paragraph{Conditions leave the network.}
Step 1 records each layer's condition K/V after positional transformation. From step 2, condition rows skip normalization, FFN and sequence-parallel exchanges, and attention reads their recorded K/V, so the source and condition rows, more than half the sequence, are processed once instead of eight times.

\subsection{Edit-focused computation (t-skip)}
\label{sec:tskip}

\paragraph{Edit-region head.}
A linear head on the final DiT features predicts, for every target row, the edit probability of its four sub-pixels. It is trained against latent-resolution edit masks of the training targets (\cref{sec:train}).
A head trained on such masks can miss an object that does not exist in the source yet, so we combine it with the model's own predicted change.
\paragraph{Mask decision.}
After the first step we mark a target row $i$ active if
\begin{equation}
\begin{aligned}
\tau_d &= \max\bigl(\operatorname{med}(d)+8\operatorname{MAD}(d),\,0.15\bigr),\\
a_i &= \mathbf{1}[\alpha_i>0.5]\;\lor\;\mathbf{1}[d_i>\tau_d],
\end{aligned}
\label{eq:active-mask}
\end{equation}
where $\alpha_i$ is the largest sub-pixel probability of the head, $d_i$ the latent change of row $i$ from the source after removing the global tone drift, and med and MAD the median and median absolute deviation over target rows; the mask is then dilated and made temporally consistent (\cref{sec:supp_mask}).
\paragraph{Schedule.}
Step 1 computes all target rows. Step 2 computes active queries and records stable K/V (int8, scale per row and head), and steps 3--8 process active rows only, so their cost scales with the active-row count.
For steps $k=2,\ldots,8$, with the mask $\mathbf a$ broadcast over row coordinates, the sampling update is
\begin{equation}
\begin{aligned}
\tilde{\mathbf x}_0^{(k)}
 &= \mathbf a\odot\hat{\mathbf x}_0^{(k)}+(1-\mathbf a)\odot\mathbf s,\\
\mathbf x_{t_{k+1}}
 &= \mathbf x_{t_k}
 +\frac{t_{k+1}-t_k}{1-t_k}
   (\tilde{\mathbf x}_0^{(k)}-\mathbf x_{t_k}),
\end{aligned}
\label{eq:sparse-update}
\end{equation}
where $t_9=1$. For local edits the delivered video blends the generated frames with the source through a weight from the edit-region head (\cref{sec:io}).

\subsection{Streaming without further training}
\label{sec:stream}
\begin{figure}[t]
\centering
\includegraphics[width=\linewidth]{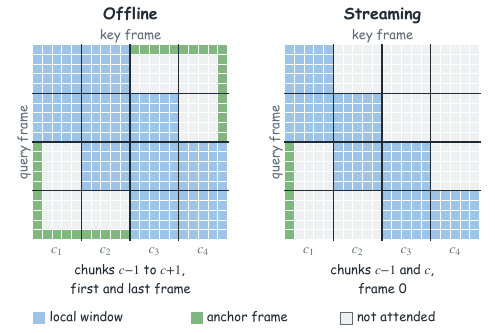}
\caption{\textbf{Target attention offline and in streaming}, over latent frames in chunks of five. Offline, the softmax window spans the neighboring chunks and the first and last frames are anchors. In streaming, the window covers only the current and previous chunk and the first frame is the only anchor, so no target frame reads the future. Each target frame also reads its own source frame and the instruction.}
\label{fig:stream_mask}
\end{figure}
\begin{figure*}[t]
\centering
\includegraphics[width=\textwidth]{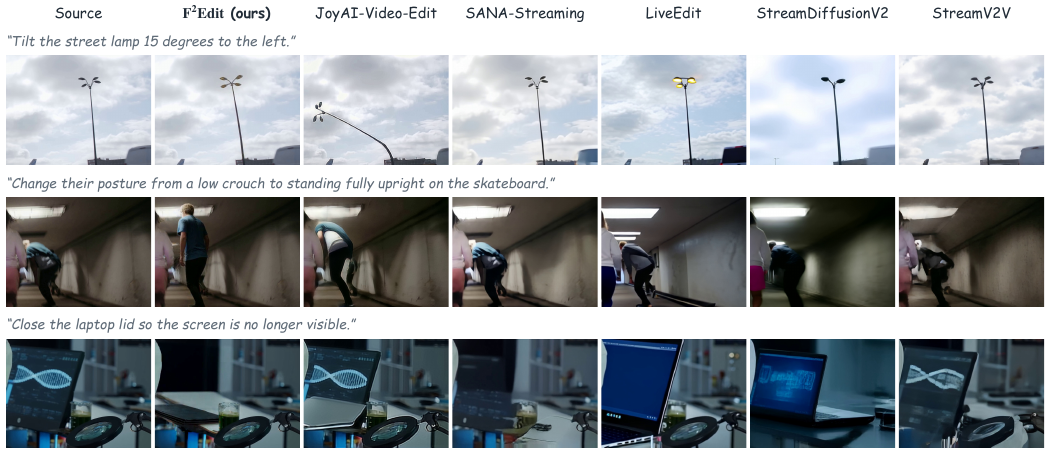}
\caption{\textbf{Streaming editors on structural edits} (STI-204, selected examples, native pixels with the same crop for every method in a row). \ours tilts the lamp, straightens the skater and closes the laptop, whereas the streaming baselines leave the source unchanged, re-render the scene or distort the geometry, as JoyAI-Video-Edit does by bending the lamp post. Smaller outputs are shown as the 1280$\times$720 files used for scoring.}
\label{fig:qual_stream}
\end{figure*}
\begin{figure*}[t]
\centering
\includegraphics[width=\textwidth]{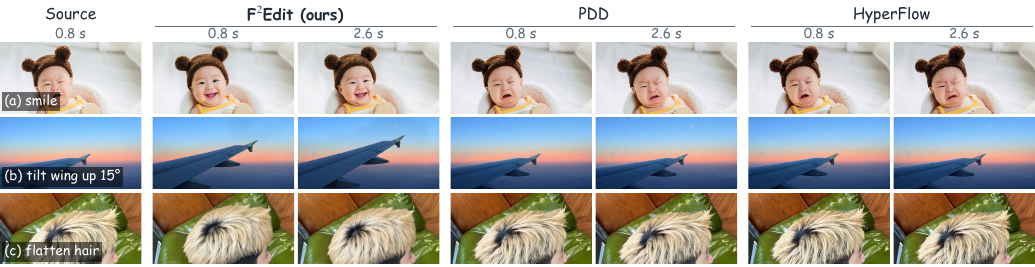}
\caption{\textbf{Structural edits on struct39}, real delivered frames at 0.8\,s and 2.6\,s with the same crop in each row. In the blind review \ours completes as many edits as PDD, and the three rows are edits that only \ours completes.}
\label{fig:struct}
\end{figure*}
The layout of \cref{sec:layout} already confines each target frame to its own source frame, so only the attention windows look ahead. We restrict them at inference without changing the weights.
The video is processed in chunks of five latent frames (17 video frames), the window unit of the softmax attention.
A source frame in chunk $c$ attends to the instruction, the source frames of chunks $c-1$ and $c$, and the first source frame.
A target frame $f$ in chunk $c$ attends to the instruction, source frame $f$, the target frames of chunks $c-1$ and $c$, and the first target frame.
The linear branch, which offline scans the whole clip in both directions, is removed, so target frames interact only through the softmax window (\cref{fig:stream_mask}).
Conditions still never read the target, so the keys and values of the instruction are computed once per stream and those of each source chunk once, in its first denoising step.
After a chunk is denoised, its clean output is noised to the source timestep $t_s$ and passed through the network once to record its keys and values.
Frames that leave the window are evicted, except the first frame.
Each chunk therefore sees only the instruction, the first frame and the previous chunk, and its cost does not grow with the length of the video (\cref{fig:stream_time}, supplement).
In streaming, the descriptive prompt and the condition tokens are computed from the first chunk only, so no future frame enters the conditions.
We stack the public four-step streaming adapter of RAVEN~\cite{lu2026raven}, trained on the undistilled H3 generator, on our eight-step weights without further training, and denoise each chunk in four steps on its schedule, $t\in\{0,0.027,0.077,0.2\}$.
Edit-focused computation carries over to each chunk (\cref{fig:method}). Step 1 computes all rows and selects active rows by \cref{eq:active-mask}, adding the region that changed in the previous chunk, dilated by two tokens. Step 2 computes all rows and records the K/V of stable rows, and steps 3 and 4 compute active rows only, with stable rows pinned to the source as in \cref{eq:sparse-update}. The first chunk computes all rows, and once the active set covers half of a chunk, that chunk and all later ones compute all rows.

\begin{table*}[t]
\centering\small
\setlength{\tabcolsep}{3pt}
\resizebox{\linewidth}{!}{%
\begin{tabular}{@{}lcccccccccccc@{}}
\toprule
& & & & & \multicolumn{2}{c}{STI-204} & \multicolumn{3}{c}{STI-204 metrics} & \multicolumn{3}{c}{DiT time} \\
\cmidrule(lr){6-7}\cmidrule(lr){8-10}\cmidrule(lr){11-13}
Method & Causal & Steps & Resolution & Stream training & judge & done & CLIP-T & CLIP-F & DINO-F & first s & s/chunk & FPS \\
\midrule
PDD LoRA~\cite{shaul2026pdd} & $\times$ & 8 & 1280$\times$736 & n/a & 2.05 & 55 & 25.75 & 99.46 & 98.96 & 282 & n/a & 0.3 \\
\ours offline & $\times$ & 8 & 1280$\times$736 & n/a & \textbf{2.40} & \textbf{84} & \textbf{26.10} & 99.30 & 98.68 & \textbf{65.6} & n/a & \textbf{1.2} \\
\midrule
JoyAI-Video-Edit~\cite{xiao2026joyai} & \checkmark & 2 & 1248$\times$720 & yes & 2.29 & 67 & 26.35 & 98.70 & 97.91 & 2.12 & 1.28 & 6.2 \\
SANA-Streaming~\cite{zhao2026sanastreaming} & \checkmark & 4 & 1280$\times$704 & yes & 1.21 & 3 & 25.92 & 98.98 & 98.12 & 0.77 & 0.63 & 38.0 \\
LiveEdit~\cite{wang2026liveedit} & \checkmark & 4 & 832$\times$480 & yes & 1.42 & 13 & 25.58 & 99.09 & 98.57 & 0.81 & 1.05 & 11.4 \\
StreamDiffusionV2~\cite{feng2025streamdiffusionv2} & \checkmark & 2 & 832$\times$480 & yes & 1.24 & 2 & 27.05 & 99.17 & 98.69 & 0.32 & 0.13 & 31.2 \\
StreamV2V~\cite{liang2024streamv2v} & \checkmark & 1 & 1280$\times$720 & none & 1.26 & 4 & 26.30 & 98.57 & 97.56 & 0.11 & 0.14 & 7.4 \\
\ours streaming & \checkmark & 4 & 1280$\times$736 & none & \textbf{2.47} & \textbf{87} & 25.96 & 99.15 & 98.57 & 5.0 & 4.3 & 3.9$^\ddagger$ \\
\bottomrule
\end{tabular}}
\caption{\textbf{Offline and streaming editing at native resolution.} STI-204: Qwen3.8 judge score (1--5) and clips scoring at least 3. Metrics: CLIP-T (frame--target-caption similarity, CLIP ViT-L/14~\cite{radford2021clip}) and frame-to-frame CLIP-F and DINO-F (DINOv2-base~\cite{oquab2024dinov2}) consistency ($\times$100); StreamDiffusionV2 and StreamV2V are prompted with the target captions. DiT time (denoising network only) on two A100 GPUs with tensor parallelism for \ours (streaming: median over eight STI clips in a clean run of the final code; offline: median over STI with the earlier implementation) and medians over STI on one A100 for PDD and the streaming baselines, each at its own resolution (smaller outputs are upsampled to 1280$\times$720 before scoring): \emph{first} is the time until the first edited frame, the instruction and first chunk of 17 frames for streaming and the whole clip for offline editing; \emph{s/chunk} is the time per following chunk of 17 frames; FPS counts output frames per DiT second, in the steady state for streaming and over the whole clip for offline editing. The baselines use their own chunk sizes for \emph{s/chunk} (JoyAI-Video-Edit 8, SANA-Streaming 24, LiveEdit 12, StreamDiffusionV2 4, StreamV2V 1 frame; first chunks 1 and 9 frames for JoyAI-Video-Edit and LiveEdit). Bold: columns where \ours is best within its group. $^\ddagger$30.6 on eight B200 GPUs (\cref{tab:latency}). n/a: not applicable to offline editing. Baseline settings: \cref{sec:supp_stream_baselines}.}
\label{tab:main_stream}
\end{table*}
\begin{table}[!t]
\centering\small
\setlength{\tabcolsep}{2.6pt}
\begin{tabular}{@{}lccccc@{}}
\toprule
Method & pose & shape & expr. & rot. & pos. \\
\midrule
PDD & 23 & 8 & 21 & 1 & 2 \\
\ours offline & \textbf{35} & 7 & \textbf{39} & 1 & 2 \\
\midrule
JoyAI-Video-Edit & 25 & 15 & 23 & 1 & 3 \\
SANA-Streaming & 0 & 1 & 2 & 0 & 0 \\
LiveEdit & 0 & 3 & 10 & 0 & 0 \\
StreamDiffusionV2 & 0 & 0 & 1 & 0 & 1 \\
StreamV2V & 0 & 2 & 2 & 0 & 0 \\
\ours streaming & \textbf{30} & 14 & \textbf{38} & \textbf{2} & \textbf{3} \\
\bottomrule
\end{tabular}
\caption{\textbf{Completed edits by type on STI-204.} Clips scoring at least 3 per edit type (pose, shape, expression, rotation and position). Bold: edit types where \ours is best within its group.}
\label{tab:by_type}
\end{table}
\begin{table}[!t]
\centering\small
\setlength{\tabcolsep}{4pt}
\begin{tabular}{@{}lcc@{}}
\toprule
Seconds per chunk of 17 frames & 2$\times$A100 & 8$\times$B200 \\
\midrule
DiT, first chunk & 4.73 & 0.50 \\
DiT, later chunks & 4.32 & 0.555 \\
VAE encode / decode & 1.37 / 1.48 & 0.34 / 0.36 \\
End to end, serial & 7.2 & 1.27 \\
End to end, pipelined & 4.32$^\dagger$ & \textbf{0.707} \\
\midrule
Frames per second: DiT & 3.9 & \textbf{30.6} \\
\quad serial / pipelined & 2.4 / 3.9$^\dagger$ & 13.4 / \textbf{24.0} \\
\bottomrule
\end{tabular}
\caption{\textbf{Streaming latency} of the final lossless code at native resolution (medians over eight STI clips). A100: tensor parallelism; B200: sequence parallelism. Pipelined: DiT on seven GPUs and the VAE on the eighth, run concurrently, without the hand-off between GPUs. $^\dagger$Estimated as the slower stage with the VAE on separate GPUs; not measured, since both A100 GPUs run the DiT.}
\label{tab:latency}
\end{table}
\subsection{Training for structural edits}
\label{sec:train}
\label{sec:tone}
\paragraph{Supervised stage.}
We first fit the LoRA, the gates and the edit-region head by regression on the training triplets of \cref{sec:data}.
At a sampled step, the target velocity is $\mathbf v^\ast=\mathbf x_0-\boldsymbol\epsilon$.
With the soft edit mask $\mathbf m$ broadcast over latent channels and the squared error $\mathbf e=(\hat{\mathbf v}-\mathbf v^\ast)^2$, the velocity loss of a local edit balances the edit and background regions, and the head loss combines a class-balanced binary cross-entropy (BCE) with a Dice term,
\begin{equation}
\begin{aligned}
\mathcal L_{\rm v}&=\gamma\,\frac{\sum\mathbf m\odot\mathbf e}{\sum\mathbf m}+(1-\gamma)\,\frac{\sum(1-\mathbf m)\odot\mathbf e}{\sum(1-\mathbf m)},\\
\mathcal L_\alpha&=\pi^{-1/2}\operatorname{BCE}_{\pi}(\mathbf z,\mathbf m)+\operatorname{Dice}(\sigma(\mathbf z),\mathbf m),
\end{aligned}
\label{eq:supervised-losses}
\end{equation}
with $\gamma=0.8$, logits $\mathbf z$, the sigmoid $\sigma$, $\pi=\operatorname{clip}\bigl((1-p)/p,1,20\bigr)$ the positive weight of the BCE and $p$ the fraction of mask entries above 0.5. Global edits use the plain mean of $\mathbf e$.
A low-frequency tone loss counters the tone drift of the few-step model, and smooth input offsets with a fixed clean target train later steps to undo such drift~\cite{ning2023input}. The objective is
\begin{equation}
\mathcal L=\mathcal L_{\rm v}+0.5\,\mathcal L_\alpha+\mathcal L_{\rm tone}.
\label{eq:loss}
\end{equation}
This stage runs mostly on the multi-step model before distillation, and its last 30 updates run on the eight-step model with inputs from its own sampling trajectory (supplement).
We stop the regression here and call the model S0. Continuing it lowers the latent error but makes objects in held-out structural edits translucent (supplement), in line with the degradation reported for regression fine-tuning of timestep-distilled models~\cite{miao2025pso}.

\paragraph{Preference refinement.}
For a prompt, we draw two eight-step samples with different noise seeds. A VLM checker (Qwen3.8-27B~\cite{qwen38}) inspects frames of each output for ghosted, duplicated and missing objects and for unfinished edits. A prompt yields a pair when exactly one sample is clean, giving a winner $\mathbf x_0^{w}$ and a loser $\mathbf x_0^{l}$.
Following Diffusion-DPO~\cite{wallace2024diffusiondpo}, both are noised with the same $\boldsymbol\epsilon$ at a sampled step, and $e_\theta^{w}$ and $e_\theta^{l}$ denote the row-level velocity errors toward $\mathbf x_0^{w}-\boldsymbol\epsilon$ and $\mathbf x_0^{l}-\boldsymbol\epsilon$, with the same 0.8/0.2 edit/background balance as $\mathcal L_{\rm v}$. Relative to a frozen reference $\theta_{\rm ref}$,
\begin{equation}
\begin{aligned}
\Delta&=\bigl(e_\theta^{w}-e_{\theta_{\rm ref}}^{w}\bigr)-\bigl(e_\theta^{l}-e_{\theta_{\rm ref}}^{l}\bigr),\\
\mathcal L_{\rm DPO}&=-\log\sigma(-\beta\Delta),\qquad\beta=500.
\end{aligned}
\label{eq:dpo}
\end{equation}
No regression term toward a target video is used, and the edit-region head receives no gradient.
We run three rounds on structural training prompts; each round samples the current model, builds pairs and trains from that model, which also serves as $\theta_{\rm ref}$ (136, 120 and 65 pairs; checkpoint choice in the supplement). Preference refinement removes translucent and malformed objects that regression leaves (supplement).
All rounds run at about 0.23 megapixels, and every result in this paper uses the round-3 checkpoint at native resolution.

%% file: sec/fig_method.tex
\begin{figure*}[t]
\centering
\includegraphics[width=\textwidth]{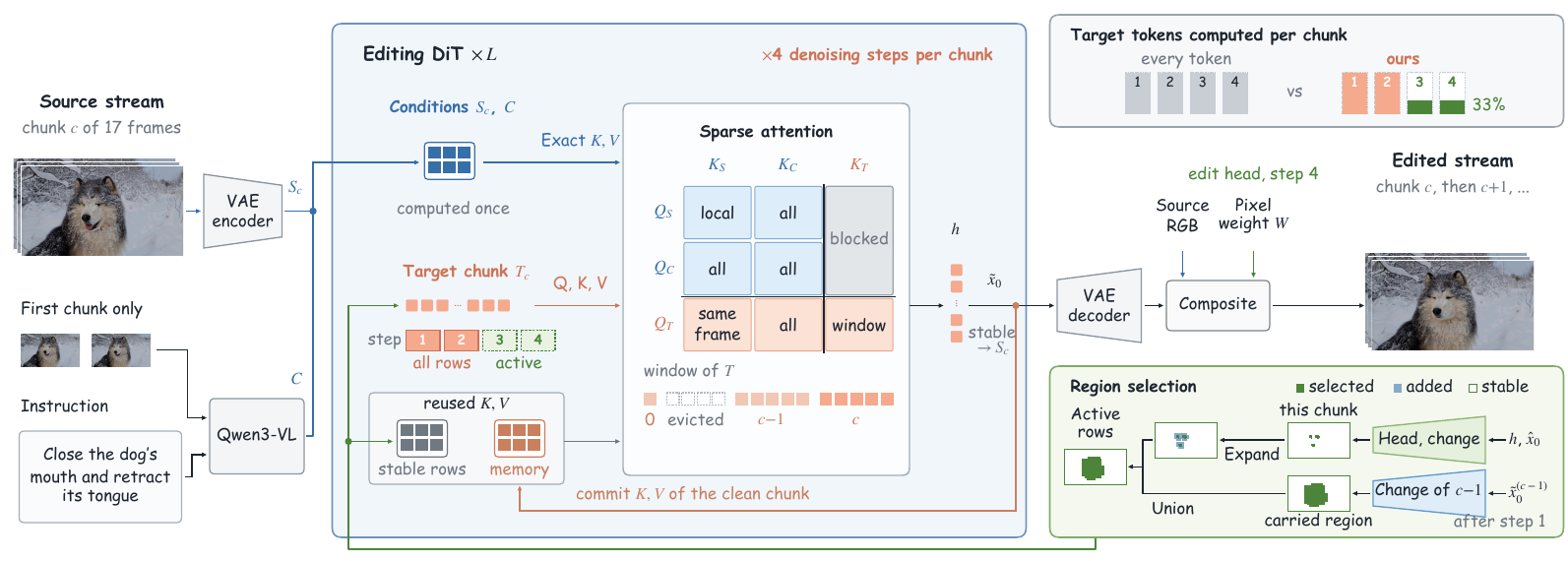}
\caption{\textbf{Overview of \ours in streaming.} The source arrives in chunks of 17 frames. In the sparse attention, the conditions $S_c$ and $C$ never read the target, so their keys and values are exact and computed once. Each target frame reads its own source frame, the instruction and a window of target frames; keys and values are reused for the stable rows of the current chunk (outside the edit region, recorded at step 2) and for the memory of frame 0 and chunk $c{-}1$, while older chunks are evicted and future chunks are never read. After step 1, the edit-region head, the latent change and the region changed in $c{-}1$ select the active rows; steps 1 and 2 compute all rows, steps 3 and 4 only the active ones, and stable rows keep the source. The decoded chunk is composited with the source, and the clean chunk is committed once to the memory. Top right: target tokens computed per step of a sparse chunk (median 33\% at steps 3 and 4 over the sparse chunks of STI-204, which are 41\% of the chunks after the first). Example: ``Close the dog's mouth and retract its tongue''.}
\label{fig:method}
\end{figure*}

%% file: sec/4_data.tex
\section{Data and Evaluation Sets}
\label{sec:data}
\paragraph{Training data.}
Local additions, removals and replacements come from Ditto-1M~\cite{bai2025ditto} (3,698 of 14k pairs kept after rule and Qwen3-VL checks), and structural edits (moves, pose, shape and position changes) from the subject-movement subset of Goku-2M~\cite{liang2026goku}, with camera motion rejected by feature matching and edit success checked by Qwen3.8-27B~\cite{qwen38}.
Grounding DINO~\cite{liu2024groundingdino} and SAM~2.1~\cite{ravi2025sam2} masks, also detected in the target for moves and replacements, supervise the edit-region head, and outside the mask the training target copies the source.
Since H3 expects descriptive prompts~\cite{h3promptguide2026}, its Qwen3-VL model writes a target prompt from source keyframes and the instruction alone, so the prompt never sees the reference edit; training and all evaluations use these prompts.
The pool has 5,794 clips at about 0.23 megapixels, 2,225 of them structural (details in \cref{sec:supp_data}).

\paragraph{Evaluation sets.}
\emph{STI-204} is an independent structural test set: Qwen3.8-27B writes structural instructions from four keyframes of IVE-Bench short source videos~\cite{chen2025ivebench}, a verifier checks them, and 204 remain (86 pose, 49 shape, 45 expression, 12 rotation and 12 position edits). It played no part in training or checkpoint selection.
\emph{IVE-215} contains the 215 IVE-Bench short clips of the subject, attribute and subject-motion categories, which our training data cover, and is scored with the official metrics. The offline sets test120 and struct39 are described in the supplement.

%% file: sec/5_experiments.tex
\section{Experiments}
\label{sec:exp}

\paragraph{Protocol.}
All results use the final model at native resolution with the descriptive prompts and one seed.
Qwen3.8-27B~\cite{qwen38} scores instruction compliance with the OpenVE-Bench rubric~\cite{openve2025}. The judge compares an output with the instruction, not with the reference video, which shows only one valid result. The offline protocol is given in \cref{sec:supp_offline}.

\begin{figure}[!t]
\centering
\includegraphics[width=\linewidth]{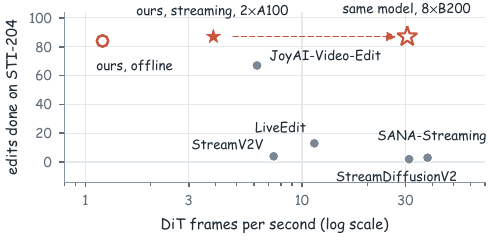}
\caption{\textbf{Completed edits against speed} on STI-204. Speed is steady-state frames per DiT second; the streaming baselines run on one A100 at their own resolution, \ours on two A100 GPUs and, with the same weights, on eight B200 GPUs.}
\label{fig:speed_quality}
\end{figure}
\begin{table}[!t]
\centering\small
\setlength{\tabcolsep}{3.5pt}
\begin{tabular}{@{}lcccc@{}}
\toprule
68 STI clips & judge & done & seam & seam$>$1.5 \\
\midrule
\textbf{Streaming} & 2.48 & 27 & \textbf{1.52} & 34\% \\
\quad no memory & 2.50 & 27 & 4.73 & 88\% \\
\quad no first-frame anchor & 2.47 & 29 & 1.53 & 29\% \\
\quad no RAVEN (own 4 steps) & 2.24 & 20 & 2.09 & 65\% \\
\quad 8 steps, no RAVEN & 2.32 & 24 & 2.47 & 87\% \\
\midrule
Offline & 2.38 & 28 & 1.25 & 12\% \\
\bottomrule
\end{tabular}
\caption{\textbf{Streaming ablation} on a fixed third of STI-204 (68 clips), set before these runs. Seam: ratio of the frame difference across chunk boundaries to the median difference within chunks, averaged over clips (1: no seam). Seam$>$1.5: share of clips with a visible seam. Without the first-frame anchor, a chunk reads only the previous chunk. 8 steps, no RAVEN: our eight-step sampling without the streaming adapter.}
\label{tab:abl_stream}
\end{table}
\begin{figure}[!tb]
\centering
\includegraphics[width=\linewidth]{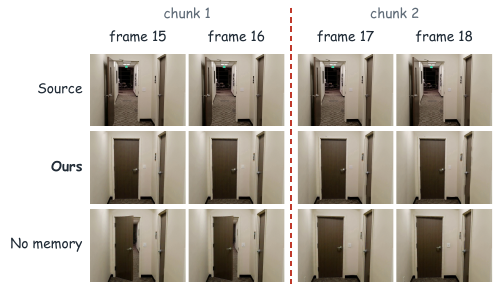}
\caption{\textbf{Memory keeps chunks continuous} (``Close the open wooden door on the left side of the hallway'', frames 15 to 18 around the first chunk boundary, native pixels). Without memory, the door is still half open in chunk 1 and closes abruptly in chunk 2 (seam ratio 6.1 at this boundary); with memory it stays closed across the boundary (1.0).}
\label{fig:abl_memory}
\end{figure}
\paragraph{Setup.} Streaming uses the final weights with the stacked adapter of \cref{sec:stream} on two A100-80G GPUs, with tensor parallelism and block-structured flash attention, in chunks of 17 frames. On STI-204 the judge scores each output from 1 to 5 against the instruction, and an edit counts as done at 3 or more.

\paragraph{Results.} Streaming keeps the quality of offline editing on structural edits (\cref{tab:main_stream}): on STI-204 it completes 4\% more edits than offline editing (judge 2.47 against 2.40; per clip 78 better, 66 worse, sign test $p=0.36$), and on IVE-215 the total score is 0.742 against 0.744 (\cref{sec:supp_ive}). It completes 30\% more edits than the strongest of the five streaming baselines, JoyAI-Video-Edit, which is close only on shape edits (\cref{fig:speed_quality,tab:by_type}), and the others mostly leave the source unchanged or re-render the scene (\cref{fig:qual_stream}). PDD keeps full bidirectional attention and edits offline in 282\,s of DiT time per clip on one A100, and \ours completes 58\% more edits. On two A100 GPUs the first edited chunk arrives after 5.0\,s of DiT time, and on eight B200 GPUs the denoising network runs at 30.6 frames per second and the pipelined system at 24.0 (\cref{tab:latency}). On ten long IVE-Bench clips of up to 49 chunks the time per chunk stays flat at about 5.6\,s, the cost of a fully computed chunk, which long streams fall back to for 91\% of their chunks (\cref{fig:latency_chunks}). In sparse chunks, steps 3 and 4 compute a median 33\% of the target tokens (\cref{fig:method}).

\paragraph{Ablation.} The judge scores sampled frames and does not see seams (\cref{tab:abl_stream,fig:abl_memory}). Memory is what keeps the chunks continuous: editing each chunk independently raises the seam ratio from 1.52 to 4.73 and leaves visible seams in 88\% of the clips instead of 34\%, while the judge score does not change (2.50 against 2.48). The streaming adapter improves both measures: without it, the judge score drops to 2.24 with our own four-step sampling and to 2.32 with eight steps, and visible seams rise to 65\% and 87\%. Dropping the first-frame anchor has little effect.

\paragraph{Offline editing.}\label{sec:exp_offline} With the full clip, the same editor completes as many held-out structural edits as PDD on struct39 and one more than dense computation of the same model, in 1.81$\times$ less DiT time (\cref{fig:struct}, \cref{sec:supp_offline}).

%% file: sec/6_conclusion.tex
\section{Limitations and Conclusion}
\label{sec:conclusion}

\paragraph{Limitations.} The target window keeps only the first frame and the previous chunk, so \ours has no long-term memory of earlier chunks. A memory mechanism for long streams is left to future work.

\paragraph{Conclusion.} \ours edits video in a stream with sparse attention: each target frame reads its own source frame and a bounded window of past targets, and the conditions never read the target. An editor trained offline thus streams at a constant cost per chunk without a causal training stage, and an edit-region head confines later steps to the edit. In streaming, \ours keeps the quality of offline editing and completes more structural edits than five recent streaming editors.\label{body:end}

\section*{LLM Usage Statement}
We used LLM-based coding assistants (Claude Code and Codex) under the authors' direction to help write and run code, to perform the frame reviews reported in this paper, and to help draft and edit the text and figure scripts. The authors directed the research, verified the results and take full responsibility for all content.
Within the method, Qwen3-VL filters training pairs and rewrites instructions into descriptive prompts, and Qwen3.8-27B checks training pairs, labels preference pairs and scores outputs (\cref{sec:data,sec:train,sec:exp}).

%% file: sec/X_suppl.tex
\clearpage
\setcounter{page}{1}
\renewcommand{\thepage}{S\arabic{page}}
\raggedbottom
\maketitlesupplementary
\setcounter{section}{0}\setcounter{figure}{0}\setcounter{table}{0}
\renewcommand{\thesection}{S\arabic{section}}
\renewcommand{\thefigure}{S\arabic{figure}}
\renewcommand{\thetable}{S\arabic{table}}

\renewcommand{\theHsection}{supp.\arabic{section}}
\renewcommand{\theHfigure}{supp.\arabic{figure}}
\renewcommand{\theHtable}{supp.\arabic{table}}

\paragraph{\mbox{Overview.}}
\Cref{sec:supp_method,sec:supp_data,sec:supp_mask} describe training, data selection and the mask decision. \Cref{sec:supp_ive,sec:supp_stream_baselines,sec:supp_offline,sec:supp_scoring} give the evaluation protocols, ablations and paired tests. \Cref{sec:supp_videos} shows more streaming results, and \cref{sec:supp_ethics} documents data use and compute.

\section{Method details}
\label{sec:supp_method}
\paragraph{\mbox{Supervised stage.}}
For supervised training, \cref{eq:loss} uses a region-balanced velocity loss ($\gamma=0.8$), class-balanced binary cross-entropy and Dice loss on the edit-region logits ($\lambda_\alpha=0.5$), and a tone loss ($\lambda_{\rm tone}=1$). For a latent $\mathbf y$ with $F$ frames and 24 channels, we average each row's four sub-positions. We then compute per-frame channel means $\mu(\mathbf y)$ and grid-cell channel means $G(\mathbf y)$ on a $3\times4$ landscape or $4\times3$ portrait grid. With $\overline{\|\cdot\|^2}$ denoting the mean of squared entries,
\begin{equation}
\mathcal L_{\rm tone}=\overline{\|\mu(\hat{\mathbf x}_0)-\mu(\mathbf x_0)\|^2}+\overline{\|G(\hat{\mathbf x}_0)-G(\mathbf x_0)\|^2}.
\label{eq:tone-loss}
\end{equation}
Both terms respond to background tone shifts where local targets copy the source. At steps $k\geq2$ we apply corrective tone augmentation with probability 0.5. The offset $\boldsymbol{\delta}$ sums a per-channel constant and a bilinearly upsampled $3\times3$ per-channel field with standard deviations of 0.25 and 0.125, respectively. We use the perturbed input and velocity target
\begin{equation}
\mathbf{x}_t'=\mathbf{x}_t+t\,\boldsymbol{\delta},\qquad
\mathbf v^{\ast\prime}=\mathbf v^\ast-\frac{t}{1-t}\,\boldsymbol{\delta},
\label{eq:tone-aug}
\end{equation}
so the perturbations cancel in the implied clean target, $\mathbf x_t'+(1-t)\mathbf v^{\ast\prime}=\mathbf x_0$.
We sample the eight steps uniformly. During the last 30 supervised updates, steps $k\geq2$ use the model's own rollout from noise and target velocity $\mathbf v^\ast=(\mathbf x_0-\mathbf x_{t_k})/(1-t_k)$. During these 30 updates, we halve the loss at steps 1 to 4 and cap the per-sample loss at 2.5. Eight samples form an update on two A100-80G GPUs with FSDP2. The corresponding learning rates are $5{\times}10^{-5}$ for LoRA, $2.5{\times}10^{-4}$ for the region head and $2.5{\times}10^{-6}$ for the gates.

\paragraph{\mbox{Preference rounds.}}
Starting from the supervised checkpoint S0, each round samples two outputs per structural training prompt at seeds 0 and 1 and about 0.23 megapixels. A prompt supplies a preference pair when exactly one output passes the checker. The checker inspects output frames and an edit crop for translucent, duplicated or missing objects and unfinished edits, without a reference video.
On 47 outputs labeled by frame review, the checker flagged 20 of 21 defective outputs and seven of 26 initially labeled clean. Re-inspection found defects in five of those seven, one ambiguous case and one false alarm. Subtle translucency and camera reframing can escape the check.
Updates use eight pairs and a LoRA learning rate of $5{\times}10^{-5}$ after a ten-update warm-up. The round's initial weights provide its frozen reference. Checkpoint selection combined checker labels on 51 held-out prompts at both seeds with frame review against the instructions. In the first two rounds, longer training on the same pairs reintroduced translucent objects and incomplete edits (\cref{tab:dpo_rounds}).
\begin{table}[t]
\centering\small
\caption{\textbf{Preference training and checkpoint selection.} Prompts yield a pair when exactly one of two samples passes the checker. Clean / 102 counts checker-clean held-out outputs at the selected update. The last column gives the change from S0 (68 clean). These low-resolution counts guided selection. Variation of about three per seed on near-identical clips precludes ranking the rounds by these counts. Round 3 used 243 moves and 57 pose, shape or position changes. A native-resolution fourth round with 21 pairs from round 3 gave no improvement at updates 5 or 10. We kept round 3, update 15.}
\label{tab:dpo_rounds}
\setlength{\tabcolsep}{3pt}
\resizebox{\linewidth}{!}{%
\begin{tabular}{@{}lcccccc@{}}
\toprule
Round & trained from & prompts & pairs & selected update & clean / 102 & vs.\ S0 \\
\midrule
1 & S0 & 500 & 136 & 40 & 77 & $+9$ \\
2 & round 1 & 524 & 120 & 30 & 76 & $+8$ \\
3 & round 2 & 300 & 65 & 15 & 79 & $+11$ \\
\bottomrule
\end{tabular}}
\end{table}

\paragraph{\mbox{Attention support and cache precision.}}
In offline mode a query at frame $f_i$ reads same-stream keys at $f_j$ in its own five-frame latent chunk and its neighbors according to
\begin{equation}
5(\lfloor f_i/5\rfloor-1)\le f_j
\le5(\lfloor f_i/5\rfloor+2)-1,
\label{eq:local-window}
\end{equation}
with the first and last frames also serving as query and key anchors. Target queries read source keys only at the same frame. Source and instruction queries cannot read target or audio keys.
We quantize stable-target keys and values per row and head. For a vector $\mathbf u$, the scale $s_u$ and reconstructed vector $\tilde{\mathbf u}$ are
\begin{equation}
\begin{aligned}
s_u&=\max(\|\mathbf u\|_\infty,10^{-12})/127,\\
\tilde{\mathbf u}&=s_u\operatorname{clip}
  (\operatorname{round}(\mathbf u/s_u),-127,127).
\end{aligned}
\label{eq:kv-quant}
\end{equation}
We store the scale in fp32 and cast the reconstructed vector to the attention dtype. The condition cache retains its original precision.

\paragraph{\mbox{Condition-cache implementation.}}

Step 1 computes every offline row. At each layer, each GPU caches its own heads' condition K/V after the positional transform, the instruction's linear-attention terms and the final condition hidden states. From step 2 onward, only the remaining rows pass through the transformer blocks, normalization, feed-forward networks and sequence-parallel exchanges. Attention concatenates cached and current K/V, preserving the key set and mask. In GPU self-tests the exchange path matched bit for bit, and tested linear outputs agreed within one bf16 unit in the last place. Condition closure establishes step invariance. The source and instruction rows together make up more than half the sequence, and condition reuse removes them from the row updates at all seven subsequent offline steps.

\paragraph{\mbox{Video I/O diagnostics.}}

In our diagnostic, fast YUV-to-RGB conversion truncated values and lowered mean luma by 1.25 levels. The BT.709 file matrix with accurate rounding gave a round-trip error of 0.00. We keep intermediates in lossless RGB and encode the delivered video in BT.709 with matching TV-range tags. The offline test120 path keeps all 101 frames and pads the native canvas (landscape $1280\times720$ to $1280\times736$, with corresponding padding for portrait clips). Export removes padding and VAE tail frames, returns to the source clock from the internal 24\,fps clock, and copies any source audio.

\paragraph{\mbox{Where the target approximation enters.}}
After the first offline step we select the mask, so the remaining seven steps are sparse (\cref{tab:speed_ablation}). An added object that is still absent at the decision can be missed. At the same latent $\mathbf x_t$, write $\hat{\mathbf x}_0^D$ for the dense prediction and $\hat{\mathbf x}_0^A$ for the prediction with stable features from step 1 and stable keys and values recorded with step-2 modulation and int8 rounding. With the fixed active mask $\mathbf a$ broadcast over channels and source latent $\mathbf s$, the sparse clean estimate is $\tilde{\mathbf x}_0=\mathbf a\odot\hat{\mathbf x}_0^A+(1-\mathbf a)\odot\mathbf s$. Its difference from the dense estimate is
\begin{equation}
\delta\hat{\mathbf x}_0
=\mathbf a\odot(\hat{\mathbf x}_0^{A}-\hat{\mathbf x}_0^{D})
+(1-\mathbf a)\odot(\mathbf s-\hat{\mathbf x}_0^{D}),
\label{eq:sparse-residual}
\end{equation}
where the two terms isolate cached-context error on active rows and source-pinning error on stable rows. For $t<1$, \cref{eq:clean-estimate} gives the velocity difference and the difference after one Euler step from that same state,
\begin{equation}
\delta\mathbf v_t=\frac{\delta\hat{\mathbf x}_0}{1-t},
\qquad
\delta\mathbf x_{t+\Delta t}
=\frac{\Delta t}{1-t}\,\delta\hat{\mathbf x}_0.
\label{eq:sparse-local-error}
\end{equation}
This local identity need not hold after the trajectories diverge. The change score $d_i$ subtracts the median tone offset, so a small score can coexist with a nonzero pinning residual.

\section{Data details}
\label{sec:supp_data}
\paragraph{\mbox{Editing triplets.}}
Each training triplet contains a source video, an instruction and a target video. For local additions, removals and replacements, rule filters and a Qwen3-VL check of edit completion, background preservation and visual quality retained 3,698 of 14k sampled Ditto-1M pairs~\cite{bai2025ditto}. We also include stylizations in five Ditto-1M styles.
The subject-movement subset of Goku-2M~\cite{liang2026goku} supplies structural edits. We match feature points outside the edit region to reject camera zooms and shifts, then check edit success on eight keyframes with Qwen3.8-27B~\cite{qwen38}. We exclude Goku additions made by reversing an erasure because the reversal leaves an inpainted source.

\paragraph{\mbox{Masks and targets.}}
Grounding DINO~\cite{liu2024groundingdino} locates the named object and SAM~2.1~\cite{ravi2025sam2} segments it in each frame. Moves and replacements also use target-side detections to cover the new position. We add a ring for shadows and contact, dilate by 8\,px, and feather the mask. Outside it the local training target copies the source. At latent resolution the mask supervises the region head and weights the losses in \cref{sec:train}. Training retains every frame at the original aspect ratio and about 0.23 megapixels.

\paragraph{\mbox{Descriptive prompts.}}
H3 uses descriptive prompts~\cite{h3promptguide2026}. Its Qwen3-VL model writes a six-part target description from sampled source keyframes and the instruction alone. We allow one rewrite for a missing instruction detail and discard pairs that still fail the check. \ours uses these prompts for training, preference sampling and evaluation. External editors use the input protocols in \cref{sec:supp_stream_baselines,sec:supp_offline}.

\paragraph{\mbox{Training pool.}}
Filtering removed pairs with camera misalignment (83), wrongly rendered text (58), failed prompts, or gradual or defective reference edits (30). Of the 5,794 retained clips, 2,225 are structural (880 moves, 535 pose or action changes, 472 shape changes and 338 position changes). The rest comprise 998 additions, 1,414 removals, 1,074 replacements and 83 stylizations or recolors. Preference rounds draw structural prompts from this pool.

\paragraph{\mbox{Evaluation sets.}}
\emph{test120} contains 18 additions, 30 removals, 31 recolors, 17 replacements and 24 stylizations from Ditto-1M. All 120 clips have 101 frames at $1280\times720$ (103 landscape) or $720\times1280$ (17 portrait). No sample ID, source path or source SHA-256 hash matches the training set.
\emph{struct39} contains 15 pose or action changes, 13 position changes and 11 shape changes from Goku-2M, each 81 frames at native resolution. We held out these clips by source hash. Their prompts belong to the 51 held-out prompts used for preference checkpoint selection.
\emph{STI-204} starts from all 400 IVE-Bench short source videos~\cite{chen2025ivebench}, resized to $1280\times720$ with every frame kept. Qwen3.8-27B sees four source keyframes and proposes a change to a single target, visible from frame one. The assigned type cycles through pose, shape, rotation, expression and position. We exclude additions, removals and changes to color, style, background or camera. If no suitable target is found or a second query to the same model rejects the target, edit type or feasibility, we try the next type, up to five. This yielded instructions for 295 sources.
Before running any editor, we reviewed all 295 instructions. We dropped eight nonstructural or visually unverifiable changes and excluded poses that only freeze motion. We relabeled head tilts and arm postures as pose edits and mouth or eye changes as expression edits. For each of two near-duplicate instructions (a toothy smile and turning the head to the camera), we kept the first 20 by source ID. The resulting set has 86 pose, 49 shape, 45 expression, 12 rotation and 12 position edits. \Cref{fig:sti_examples} illustrates the three most frequent types. For example, one shape instruction asks for a laptop lid to be closed until the screen is hidden. A position instruction asks to move a small white boat to the left of a larger vessel's wake. Scoring uses the instruction because no reference edit exists. STI-204 and IVE-215 (\cref{sec:supp_ive}) share 119 source videos and use different instructions.

\section{Mask decision details}
\label{sec:supp_mask}
For row $i$, $\alpha_i=\max_{p=1,\ldots,4}\sigma(z_{ip})$ takes the largest sigmoid probability among its four sub-pixel logits. To compute $d_i$ in \cref{eq:active-mask}, subtract the source from the predicted clean latent and subtract the median residual across rows separately for each of the 96 coordinates. The score is the mean absolute value over those coordinates. We use the scaled median absolute deviation $1.4826\operatorname{med}|d-\operatorname{med}(d)|$. If at least half the rows are active, we activate the whole target. Otherwise we dilate by one spatial row and one latent frame, then fill temporal gaps between active frames at each cell. A cell active in at least 25\% of frames after dilation stays active throughout the mask's temporal window. This window spans the clip offline and the current chunk in streaming.

\section{IVE-215}
\label{sec:supp_ive}
\begin{table}[t]
\centering\small
\caption{\textbf{Official IVE-Bench scores on IVE-215} (higher is better). Bold marks the column in which streaming \ours exceeds JoyAI-Video-Edit. The lower panel gives the sample counts.}
\label{tab:supp_ive}
\begin{tabular}{@{}lcccc@{}}
\toprule
Method & Total & Quality & Compl. & Fidelity \\
\midrule
\ours offline & 0.744 & 0.824 & 0.540 & 0.867 \\
\midrule
JoyAI-Video-Edit~\cite{xiao2026joyai} & 0.771 & 0.851 & 0.606 & 0.857 \\
\ours streaming & 0.742 & 0.809 & 0.557 & \textbf{0.861} \\
\bottomrule
\end{tabular}
\par\smallskip
\begin{tabular}{@{}lr l@{}}
\toprule
Category & Clips & Edit types (clips) \\
\midrule
Subject & 91 & Remove 33, replace 30, add 28 \\
Attribute & 60 & Recolor 30, scale 17, move 13 \\
Subject motion & 64 & Single subject 34, multiple 30 \\
\bottomrule
\end{tabular}
\end{table}
We evaluate the three IVE-Bench categories represented in training with the official evaluation script, changing only the local model paths. The total scores are 0.742 for streaming \ours and 0.744 for offline \ours (\cref{tab:supp_ive}). The five streaming baselines are compared on all 204 clips of STI-204. Given the IVE evaluation cost of about 2.8 hours on two GPUs per run, we also scored JoyAI-Video-Edit, the strongest streaming baseline by completed STI-204 edits. JoyAI scores higher overall and on quality and instruction compliance. Streaming \ours scores higher on video fidelity. Its semantic fidelity exceeds JoyAI's on 167 clips and is lower on 48 (paired sign test, $p<10^{-5}$).

\section{Streaming cost and baselines}
\label{sec:supp_stream_baselines}
\begin{figure}[t]
\centering
\includegraphics[width=\linewidth]{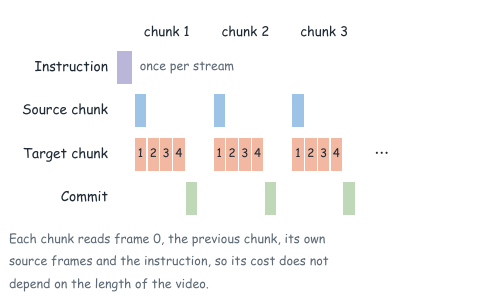}
\caption{\textbf{Computation per chunk in streaming.} The instruction is encoded once per stream, each source chunk once in its first denoising step, and each chunk is denoised in four steps and then committed once to record its keys and values.}
\label{fig:stream_time}
\end{figure}
\begin{figure}[t]
\centering
\includegraphics[width=\linewidth]{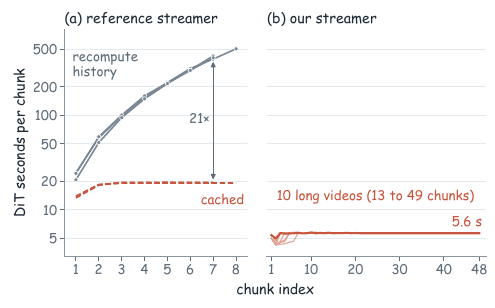}
\caption{\textbf{DiT seconds per chunk} on two A100 GPUs (log scale, last partial chunk omitted). (a) In a reference implementation, recomputing the visible history grows to about 400\,s per chunk by chunk 7 (three STI clips), 21 times the cached loop of the same code. (b) Our streamer stays flat over ten long IVE-Bench videos of up to 49 chunks, about 5.6\,s for a fully computed chunk and less for sparsely computed ones. These runs used the lossless code before the fused kernels of \cref{tab:latency}, which take 4.32\,s per later chunk.}
\label{fig:latency_chunks}
\end{figure}
\begin{figure*}[t]
\centering
\includegraphics[width=\textwidth]{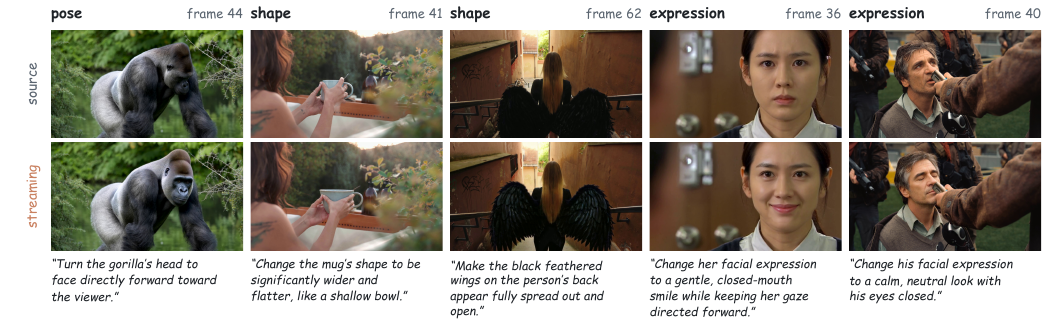}
\caption{\textbf{STI-204 edits by streaming \ours}: pose, shape and expression, the three most frequent types (180 of the 204 clips). Each column shows the source (top) and the streamed output (bottom) at the same frame, full 1280$\times$720 frames at native pixels, with the instruction below. Every instruction asks for a static change of a single target that is visible from the first frame.}
\label{fig:sti_examples}
\end{figure*}
\paragraph{\mbox{Common protocol.}}
We run the five streaming baselines on all 204 STI clips with their released code, weights and default seeds on one A100-80G. Outputs retain the source frame count and rate. We synchronize CUDA around each DiT call, including cache writes. \emph{First} includes text or condition encoding and first-chunk DiT time, excluding prompt rewriting and the VAE. \emph{s/chunk} is the median DiT time over interior chunks. FPS divides frames per chunk by this median. StreamDiffusionV2 and StreamV2V require target captions. Qwen3.8-27B writes each caption (up to 45 words) from the first source frame and instruction. We use the same captions for CLIP-T in \cref{tab:main_stream}.

\paragraph{\mbox{JoyAI-Video-Edit~\cite{xiao2026joyai}.}}
The default session uses two steps, one frame in the first chunk and eight thereafter. It caches up to eight temporal positions and freezes keys and values for static frames. Both dimensions must be multiples of 24. We run at 1248$\times$720 and resize to 1280$\times$720 by bicubic interpolation. Qwen3.8-27B replaces quantized Qwen3.6-27B in the official rewrite template for all 419 instructions. The released fused kernels target Blackwell. On A100 we use bf16 PyTorch implementations of modulated layer normalization, RMS normalization and interleaved rotary embedding, checked against the training code. JoyAI reports 30 FPS on B200.

\paragraph{\mbox{SANA-Streaming~\cite{zhao2026sanastreaming}.}}
The 2B 720p checkpoint takes the raw instruction with four steps, guidance 1 and two cached blocks with a sink token. It generates 1280$\times$704 in chunks of 24 frames (17 to 33 initially). We crop eight source rows from the top and bottom and replicate the output edge rows to restore 1280$\times$720 without resampling.

\paragraph{\mbox{LiveEdit~\cite{wang2026liveedit}.}}
We use raw instructions, four steps and 832$\times$480 outputs in 12-frame chunks (nine initially). Clips up to 81 frames use causal attention. The 112 longer clips use a nine-latent-frame window with three sink frames. We resize outputs to 1280$\times$720 by bicubic interpolation.

\paragraph{\mbox{StreamDiffusionV2~\cite{feng2025streamdiffusionv2}.}}
In single-stream mode, we use the released causal video-to-video checkpoint for Wan2.1-T2V-1.3B~\cite{wan2025} with two steps, noise scale 0.8 and four-frame chunks at 832$\times$480. A one-chunk lag makes the first timing span two passes. We resize outputs as for LiveEdit.

\paragraph{\mbox{StreamV2V~\cite{liang2024streamv2v}.}}
Stable Diffusion 1.5 with LCM LoRA and the tiny autoencoder runs frame by frame at 1280$\times$720, with one step, strength 0.4 and guidance 1. The feature bank uses injection 0.95, a similarity threshold of 0.95 and at most four cached frames. We replace TensorRT with the equivalent PyTorch network.

\paragraph{\mbox{PDD LoRA~\cite{shaul2026pdd}.}}
The official H3 Ref2VA pipeline takes our descriptive prompts and covers the source duration at 1280$\times$736 with the eight-step LoRA and guidance 1. Grouped CPU offload fits one A100, and DiT time includes weight transfers. The median in \cref{tab:main_stream} covers the 155 clips generated on A100. The remaining clips generated on other GPUs contribute only to quality scores.

\paragraph{\mbox{Eight-GPU latency.}}
\Cref{tab:latency} uses the same eight STI clips as the A100 column, at 1280$\times$736 after a discarded warm-up, on eight B200s (183\,GB each, all-pairs NVLink). The DiT uses eight-way sequence parallelism (DeepSpeed-Ulysses~\cite{jacobs2023ulysses}). Eight-way tensor parallelism takes 0.673\,s per chunk. In the serial configuration the same GPUs also encode, decode and composite the video. For the pipelined configuration we timed the two stages concurrently. The DiT took 0.575\,s per chunk on seven GPUs, and encoding, decoding and compositing took 0.707\,s on the eighth. For 17-frame chunks the estimated steady-state throughput is $17/\max(0.575,0.707)\approx24.0$ FPS, excluding cross-GPU latent transfers. The decoder reads two latents ahead, adding one chunk of latency excluded from the table. From these stage times, the first edited frames are ready about 2\,s after the first 17 source frames arrive. \emph{Lossless} refers to the DiT optimizations. On three clips on two A100s, the optimized DiT produced latents byte-identical to those of the configuration used for quality evaluation. Eight-GPU reductions run in a different order and their outputs differ from the two-GPU run. The fused VAE has 0.5\% relative latent error and the same reconstruction PSNR.

\section{Offline editing}
\label{sec:supp_offline}
\paragraph{\mbox{Protocol.}}
For the offline comparison in \cref{sec:exp_offline}, dense inference and \ours use the same final weights, eight denoising steps, descriptive prompts, seed and native resolution. Each clip runs twice in one warmed-up process on two A100-80G GPUs with Ulysses sequence parallelism of two and layer-wise weight offload. Dense inference updates every token at every step. Both methods apply the composite in \cref{sec:io}. Delivered time includes prompt and source encoding, DiT inference, VAE decoding and compositing.

Qwen3.8-27B~\cite{qwen38} uses source and output frames to score each delivered edit against the original instruction with the OpenVE-Bench rubric~\cite{openve2025}. A separate, author-directed LLM agent reviews all struct39 outputs in shuffled order with method identities hidden. It marks an edit complete if the change appears by mid-clip and persists while the rest of the scene is preserved. Neither evaluation uses the reference edit. Background PSNR compares the output with the source outside an enlarged target box detected on the source alone.

\subsection{Offline speed}
\label{sec:exp_speed}
\begin{table}[t]
\centering\small
\caption{\textbf{Speed ablation on 12 local test120 clips.} Configurations alternate in one process. DiT seconds are means for each edit type and across all 12 clips. DiT speedup is relative to dense. Delivered seconds include compositing. Condition reuse caches condition K/V exactly. Target skipping updates active rows after step 1 (38\% on average). Stable records follow \cref{sec:tskip}. Bold marks the best value per column.}
\label{tab:speed_ablation}
\setlength{\tabcolsep}{3pt}
\resizebox{\linewidth}{!}{%
\begin{tabular}{@{}lccccccc@{}}
\toprule
 & \multicolumn{5}{c}{DiT seconds} & & \\
\cmidrule(lr){2-6}
Configuration & removal & addition & replacement & recolor & all 12 & DiT $\times$ & delivered s \\
\midrule
dense & 163.4 & 163.5 & 163.1 & 161.6 & 162.9 & 1.00 & 201.1 \\
condition reuse (s-skip) & 106.4 & 109.1 & 106.9 & 106.6 & 107.3 & 1.52 & 145.0 \\
target skipping (t-skip) & 138.2 & 139.5 & 151.6 & 165.2 & 148.6 & 1.10 & 186.4 \\
s-skip + t-skip & 70.6 & 73.4 & 85.8 & 96.9 & 81.7 & 2.00 & 117.5 \\
+ stable records (\ours) & \textbf{56.8} & \textbf{61.4} & \textbf{77.7} & \textbf{92.8} & \textbf{72.2} & \textbf{2.26} & \textbf{107.8} \\
\bottomrule
\end{tabular}}
\end{table}
On test120, smaller edit regions leave fewer active target tokens and yield larger speedups (\cref{tab:timing}). Across 96 local edits, \ours reduces DiT time from 164.6 to 71.5\,s (2.30$\times$). Encoding, decoding and compositing limit the delivered speedup to 1.89$\times$.

We isolate the contributions on the first three sample IDs of each local edit type (\cref{tab:speed_ablation}). Target skipping alone still processes the conditions at every step. It gives a 1.10$\times$ speedup overall and slows down recoloring. Exact condition reuse alone gives 1.52$\times$ and combining the two gives 2.00$\times$. Reusing stable features from step 1 instead of refreshing them at step 2 and storing their K/V once in int8 raises the DiT speedup to 2.26$\times$ (1.87$\times$ delivered).

Condition reuse alone gives 47.6\,dB PSNR against dense inference, consistent with floating-point rounding. The approximate schedules give 32.8 to 34.3\,dB, and frame review finds all 12 edits complete under every configuration. Across test120, raw accelerated outputs reach 33.5\,dB against their same-seed dense counterparts. A replacement tablet glows less brightly under acceleration. On delivered videos the mean judge scores are 3.66 for \ours and 3.63 for dense, with 88 clips scoring at least 3 in each. Background PSNR to the source falls by 0.71\,dB.

\subsection{Structural edits}
\label{sec:exp_struct}
\begin{figure}[t]
\centering
\includegraphics[width=\linewidth]{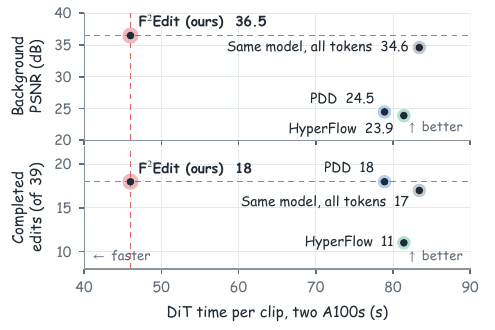}
\caption{\textbf{Quality and DiT time on struct39} on two A100s. The panels show median background PSNR outside the target (top) and blind-review completions (bottom). Kiwi-Edit and Lucy-Edit are omitted because they used one GPU at their own resolution and step count.}
\label{fig:quality}
\end{figure}

\begin{table}[t]
\centering\small
\caption{\textbf{Held-out structural edits.} The 39 clips have 81 frames each, average 0.65 megapixels and use one seed. Judge reports mean score (1--5) / number scoring at least 3. Done and partial count blind-review outcomes (one clip unverifiable for four methods). Background PSNR is the median over 30 clips with at least 5\% background. HyperFlow and PDD use H3 Ref2VA, our prompts, frame grid and two GPUs. $^\dagger$Resident DiT without offload. $^\ddagger$Raw instructions, 0.41 megapixels and one GPU. Bold marks column bests. Only two-GPU timings are comparable.}
\label{tab:struct}
\setlength{\tabcolsep}{3pt}
\resizebox{\linewidth}{!}{%
\begin{tabular}{@{}lccccc@{}}
\toprule
struct39 & judge & done & partial & bg dB & DiT s \\
\midrule
Dense (same model, all tokens) & 2.61 / 18 & 17 & 10 & 34.6 & 83.4 \\
\ours (ours) & \textbf{2.63} / 17 & 18 & 8 & \textbf{36.5} & \textbf{46.0} \\
\midrule
HyperFlow~\cite{alibabapai2026h3acc} & 1.91 / 9 & 11 & 10 & 23.9 & 81.4 \\
PDD LoRA~\cite{shaul2026pdd} & 2.50 / 18 & 18 & 7 & 24.5 & 78.9$^\dagger$ \\
Kiwi-Edit~\cite{kiwiedit} & 1.81 / 7 & 0 & 14 & 21.5 & 29.5$^\ddagger$ \\
Lucy-Edit~\cite{lucyedit} & 1.07 / 0 & 1 & 0 & 30.3 & 71.6$^\ddagger$ \\
\bottomrule
\end{tabular}}
\end{table}
Structural edits keep 64\% of target tokens active, compared with 36\% for local edits. DiT time falls from 83.4 to 46.0\,s (\cref{tab:struct}). The blind review counts 18 complete edits for \ours and 17 for dense. The judge gives mean scores of 2.63 and 2.61, respectively, with 17 and 18 clips reaching 3. PDD~\cite{shaul2026pdd} also completes 18 edits but takes 1.72$\times$ our mean DiT time, is slower on every clip and often changes the framing or background (\cref{fig:quality}). \Cref{fig:struct} shows three edits that only \ours completes.

\subsection{Ablations}
\label{sec:exp_ablation}
\begin{figure*}[t]
\centering
\includegraphics[width=\textwidth]{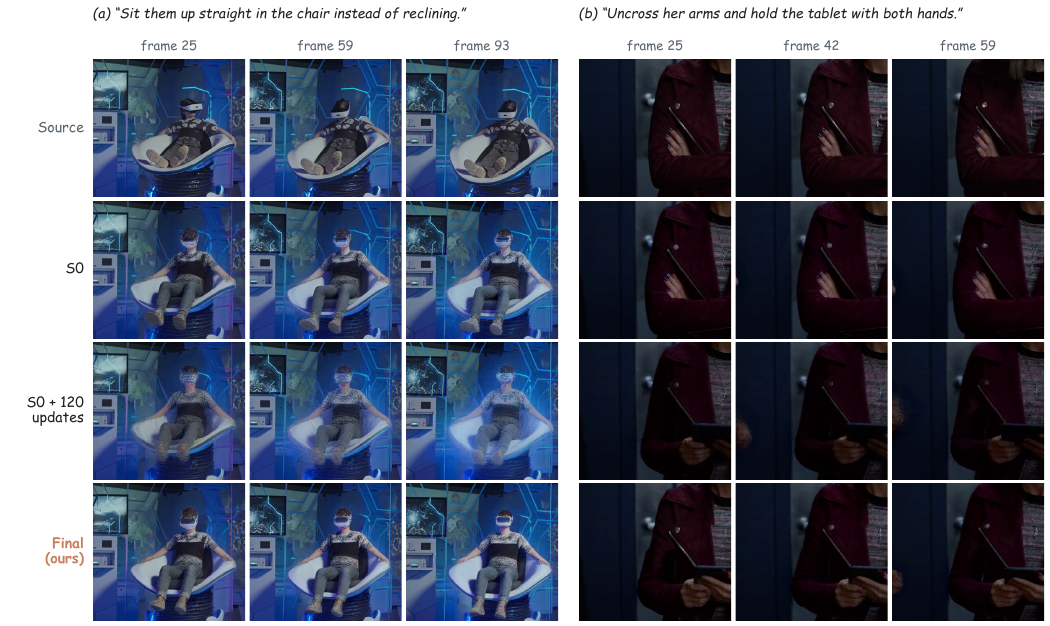}
\caption{\textbf{Effect of continued regression} on STI-204. The three rows use S0, S0 after 120 further regression updates and the final preference-refined weights. All use streaming inference at 1280$\times$720, one seed and native-pixel crops. (a) All three sit the person upright. After continued regression the backrest shows through the legs. (b) S0 leaves the arms crossed. Both later checkpoints put the tablet in both hands.}
\label{fig:regress}
\end{figure*}

\paragraph{\mbox{Continued regression.}}
Another 120 updates from S0 with the same supervised recipe reduce held-out latent error from 0.320 to 0.291 but make previously solid objects translucent. \Cref{fig:regress} isolates the weights in the native streaming configuration of \cref{sec:stream}. Preference refinement therefore starts from S0 and omits the regression loss.

\begin{figure}[t]
\centering
\includegraphics[width=\linewidth]{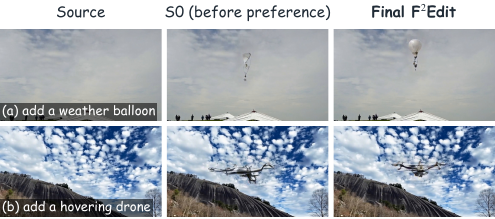}
\caption{\textbf{Preference refinement on test120, frame 40.} Three rounds of preference refinement correct the translucent and malformed objects visible at S0.}
\label{fig:pref}
\end{figure}

\paragraph{\mbox{Preference refinement.}}
On struct39, S0 completes 15 edits and partially completes nine with the same schedule. Its mean judge score is 2.38, with 17 clips scoring at least 3 and a mean DiT time of 48.3\,s. The refined model completes 18 edits. Paired review favors the refined model on five clips and S0 on none. Since struct39 shares prompts with checkpoint selection, we also evaluate test120, which was excluded from selection. The mean judge score rises from 3.50 to 3.66. Scores rise by more than 0.3 on 34 clips and fall by more than 0.3 on 15. Of the 33 largest changes, frame review favors refinement clearly on four and slightly on two, favors S0 slightly on three and finds 24 ties (\cref{fig:pref}).

\subsection{Edit-preserving composite}
\label{sec:io}
For local edits the delivered frames blend generated RGB $\mathbf G$ with source RGB $\mathbf S$ using a pixel weight $W\in[0,1]$,

\begin{equation}
\mathbf Y=W\odot\mathbf G+(1-W)\odot\mathbf S,\qquad
\mathbf Y-\mathbf S=W\odot(\mathbf G-\mathbf S).
\label{eq:composite-residual}
\end{equation}
At the last denoising step we ramp the edit head probability $\alpha$ on the latent grid as $w=\operatorname{clip}\bigl((\alpha-0.3)/0.4,0,1\bigr)$. We map it to pixels through the VAE frame groups and padding, dilate by 12\,px and apply a Gaussian blur with $\sigma=6$\,px and radius 18\,px. Wherever $W=0$, \cref{eq:composite-residual} preserves the source exactly. Blending never amplifies the difference from the source. For any region $B$ and $p\geq1$, $\|\mathbf Y-\mathbf S\|_{p,B} \leq \|W\|_{\infty,B}\,\|\mathbf G-\mathbf S\|_{p,B}$. Blending can retain background differences or weaken edits at feathered boundaries. Stylizations skip compositing.

\paragraph{\mbox{Limitations of offline acceleration.}}
Blind review rates approximate target reuse worse than dense inference on two struct39 clips and better on two. Linear attention still processes the full target layout, so DiT time does not decrease in proportion to the skipped tokens.

\begin{table}[t]
\centering\small
\caption{\textbf{Dense $\rightarrow$ \ours on test120.} Runs alternate in one process at native resolution with identical weights. Active is the mean share of target tokens updated after the decision. Delivered time covers the model request and compositing (about 4\,s for the composite). Stylizations retain all target tokens and benefit from condition reuse alone.}
\label{tab:timing}
\setlength{\tabcolsep}{2.5pt}
\resizebox{\linewidth}{!}{%
\begin{tabular}{@{}lrcccc@{}}
\toprule
test120 & $n$ & active & DiT s & DiT $\times$ & delivered s \\
\midrule
removal & 30 & 15\% & 164.9 $\rightarrow$ 60.0 & 2.75 & 202.5 $\rightarrow$ 95.5 \\
addition & 18 & 24\% & 164.9 $\rightarrow$ 64.2 & 2.57 & 203.0 $\rightarrow$ 100.3 \\
replacement & 17 & 43\% & 164.8 $\rightarrow$ 75.1 & 2.19 & 202.3 $\rightarrow$ 110.8 \\
recolor & 31 & 60\% & 164.1 $\rightarrow$ 84.8 & 1.94 & 202.1 $\rightarrow$ 120.6 \\
local edits & 96 & 36\% & 164.6 $\rightarrow$ 71.5 & 2.30 & 202.4 $\rightarrow$ 107.2 \\
stylization & 24 & 100\% & 164.7 $\rightarrow$ 107.2 & 1.54 & 203.3 $\rightarrow$ 144.0 \\
all & 120 & 49\% & 164.6 $\rightarrow$ 78.6 & 2.09 & 202.6 $\rightarrow$ 114.6 \\
\bottomrule
\end{tabular}}
\end{table}

\subsection{Temporal examples}
\begin{figure*}[p]
\centering
\includegraphics[width=\textwidth,height=0.86\textheight,keepaspectratio]{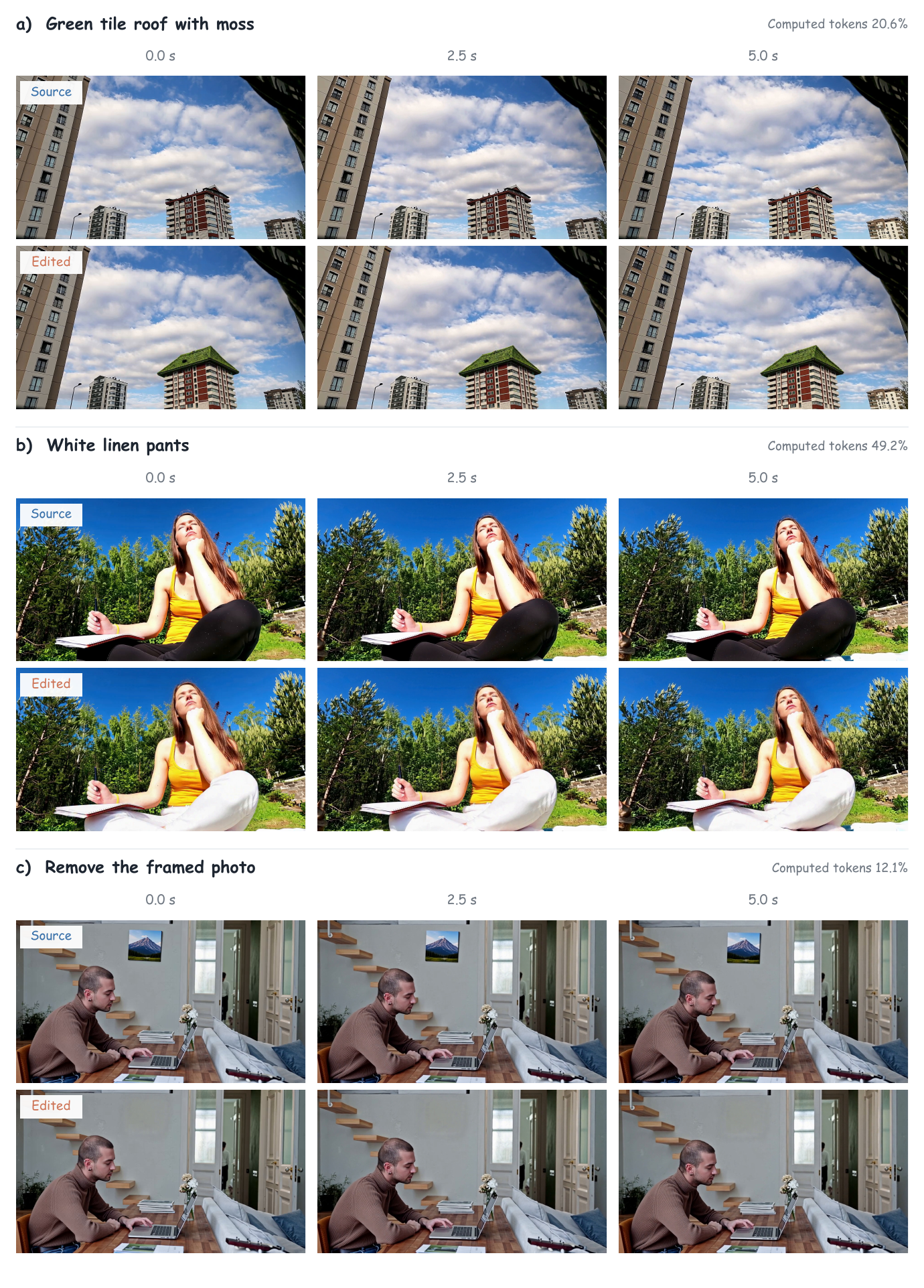}
\caption{\textbf{Three test120 edits over time.} Each source/output pair shows frames 0, 50 and 100 (0, 2.5 and 5\,s) at the native $1280\times720$ resolution. The computed-token fraction is the share of target tokens the final accelerated model updates after step 1, averaged over the clip. \Cref{sec:exp_struct} covers structural edits.}
\label{fig:temporal_full}
\end{figure*}

\Cref{fig:temporal_full} shows three test120 edits over time.

\section{Scoring and statistics}
\label{sec:supp_scoring}
\paragraph{\mbox{Judge.}}
Qwen3.8-27B~\cite{qwen38} applies the OpenVE-Bench rubric~\cite{openve2025} with greedy decoding and thinking disabled. STI-204 uses the local-change rubric for all five structural types. On test120 the rubric follows the clip category (local addition, removal or change, or global style). The judge receives the original instruction and paired source and output frames, with no reference edit. We score the delivered outputs, including the composite for \ours (\cref{sec:io}).

We align source and output at 20\,fps and use their common duration. The six sample times per view are 0, 20, 40, 60, 80 and 100\% of that span, offset by 0, 7 or 14 percentage points across views and clipped at the last frame. Full frames have a maximum long side of 640 pixels. On STI-204 we add matching crops when persistent changes cover a nonzero area of at most 30\% of the frame. A pixel counts as changed if any RGB channel differs by more than 40 on a 0--255 scale in over 15\% of frames.

The judge scores instruction compliance, consistency and detail fidelity, and visual quality and stability from 1 to 5. The rubric caps the latter two at the compliance score. We average the three dimensions within each view, then average the valid view scores. A clip counts as complete at a mean of 3 or above (\cref{tab:main_stream,tab:by_type,tab:abl_stream}). The judge column in \cref{tab:struct} uses the same scoring rule. The completion and partial-edit columns there come from a separate blind review.

\paragraph{\mbox{Judge and training data.}}
The same Qwen model writes and verifies STI-204 instructions, produces target captions for \cref{sec:supp_stream_baselines}, rewrites JoyAI prompts and scores edited videos. For preference labeling, a separate defect-check prompt uses only structural training clips (\cref{sec:train}). STI-204, IVE-215 and test120 supply no preference pairs. The official IVE-Bench evaluation uses its own models (\cref{tab:supp_ive}).

\paragraph{\mbox{Paired tests on STI-204.}}
Streaming \ours alone completes 44 edits that JoyAI-Video-Edit misses, and JoyAI alone completes 24 (exact McNemar $p=0.021$, \cref{tab:paired}). The corresponding counts against offline \ours are 24 and 21 ($p=0.77$). Each other streaming baseline completes at most two edits missed by streaming \ours ($p<10^{-21}$). On the underlying judge score, streaming \ours outscores JoyAI on 93 clips and scores lower on 77 (sign test $p=0.25$).

\begin{table}[t]
\centering\small
\caption{\textbf{Paired completion counts on STI-204.} Streaming \ours completes 87 of 204 edits (judge score $\geq3$). Each row gives the other method's total and the counts completed by only one method. Bold marks the larger of these two counts. The exact two-sided McNemar test uses the discordant pairs.}
\label{tab:paired}
\setlength{\tabcolsep}{3pt}
\resizebox{\linewidth}{!}{%
\begin{tabular}{@{}lcccc@{}}
\toprule
compared method & done & only \ours & only this method & McNemar $p$ \\
\midrule
\ours offline & 84 & \textbf{24} & 21 & 0.77 \\
JoyAI-Video-Edit & 67 & \textbf{44} & 24 & 0.021 \\
SANA-Streaming & 3 & \textbf{84} & 0 & $1{\times}10^{-25}$ \\
LiveEdit & 13 & \textbf{74} & 0 & $1{\times}10^{-22}$ \\
StreamDiffusionV2 & 2 & \textbf{86} & 1 & $1{\times}10^{-24}$ \\
StreamV2V & 4 & \textbf{85} & 2 & $5{\times}10^{-23}$ \\
\bottomrule
\end{tabular}}
\end{table}

\begin{figure*}[t]
\centering
\includegraphics[width=\textwidth]{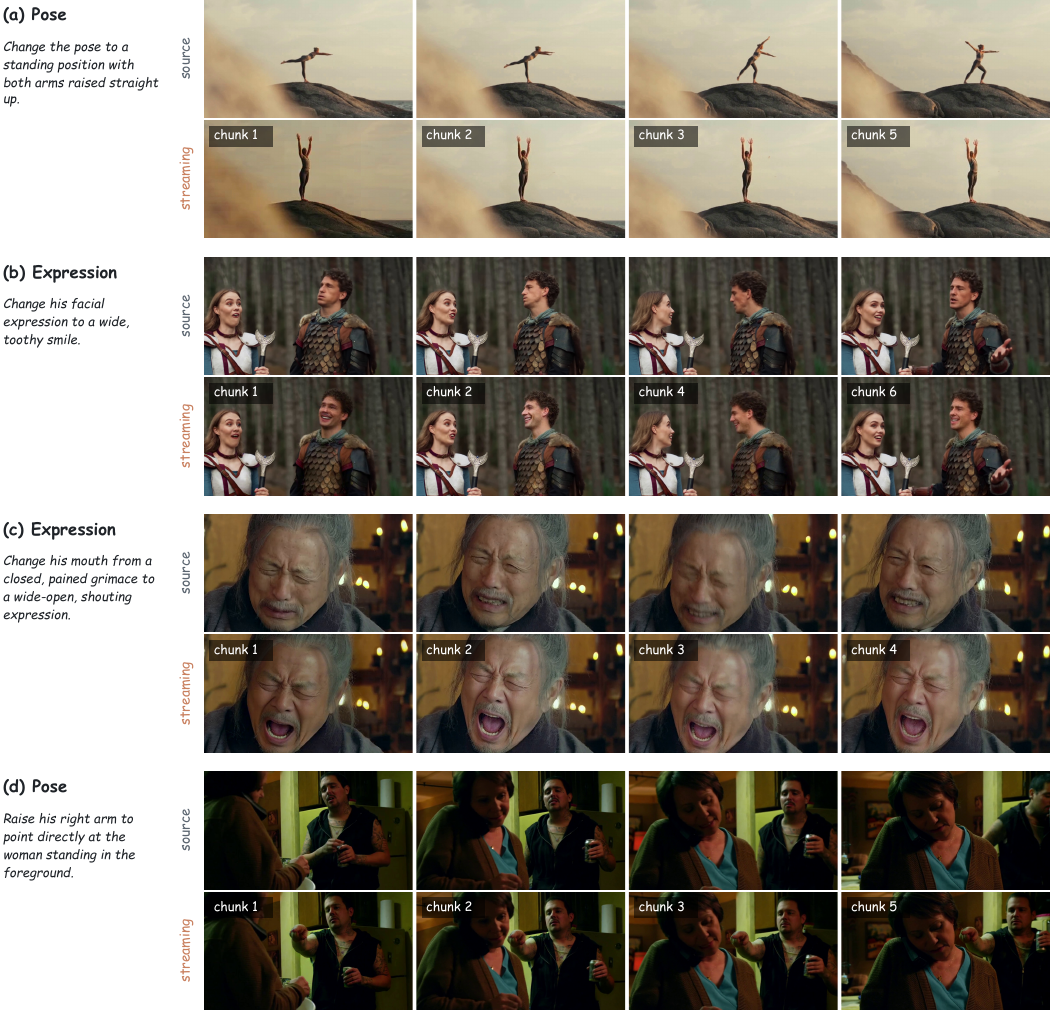}
\caption{\textbf{Streaming pose and expression edits on STI-204.} Each column shows the same frame in the source and output. In (a), the person stands with both arms overhead. The foreground rock briefly darkens in the first chunk.}
\label{fig:gallery2}
\end{figure*}
\section{More streaming results}
\label{sec:supp_videos}
\begin{figure*}[t]
\centering
\includegraphics[width=\textwidth]{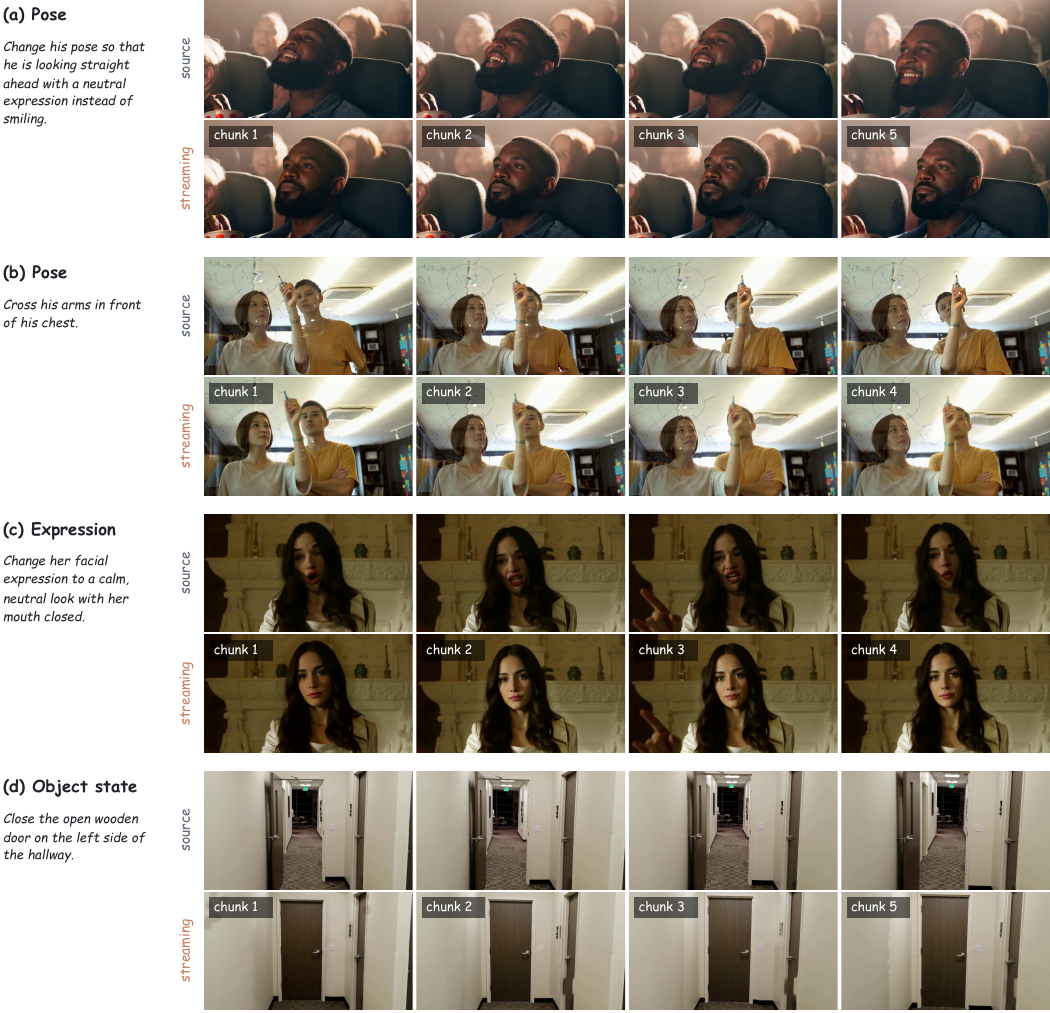}
\caption{\textbf{Streaming edits on STI-204.} Each pair shows the source and final output in the same chunk. In (b), the man folds his arms earlier in the edited clip. Panel (d) uses a rerun of the hallway example from the main paper with the same configuration.}
\label{fig:gallery}
\end{figure*}
\begin{figure*}[p]
\centering
\includegraphics[width=\textwidth,height=0.88\textheight,keepaspectratio]{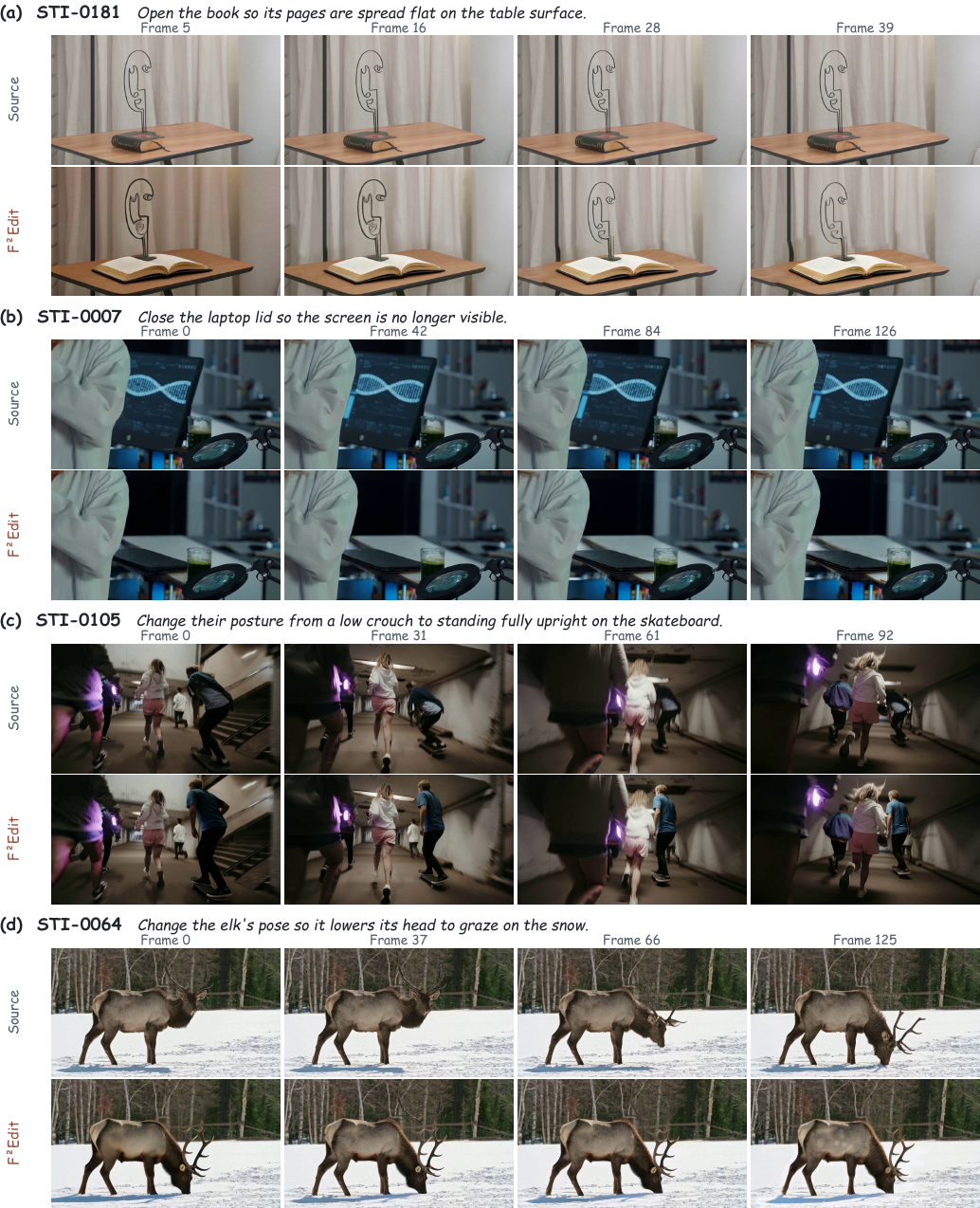}
\caption{\textbf{Streaming structural edits on STI-204.} Each column pairs a source frame with the final \ours output at the same zero-based frame index. The crop is fixed within each clip. Panels (b) and (c) use reruns of the main-paper examples with the same configuration. In (d), the output shows the elk grazing from the start. The source elk lowers its head later in the clip.}
\label{fig:supp_structural_changes}
\end{figure*}
\Cref{fig:supp_structural_changes} compares structural changes at four points in each clip. We reran the main-paper examples with the same model configurations and prompt generator. Across four clips, 21 matched frames had a median PSNR of 39\,dB against the original runs. The frames in \cref{fig:sti_examples,fig:regress,fig:gallery2,fig:gallery} come from the archived runs.

Without memory, the chasuble in \cref{fig:teaser}(b) shortens again each chunk. Its ratio of boundary to within-chunk frame differences is 2.2--3.5 without memory and 0.9--1.2 with memory.

\section{Data use and compute}
\label{sec:supp_ethics}
We use Ditto-1M~\cite{bai2025ditto}, Goku-2M~\cite{liang2026goku} and IVE-Bench~\cite{chen2025ivebench} under their respective licenses. STI-204 adds instructions to existing clips without collecting new videos or personal data. Pose and expression edits can misrepresent people and should be labeled as edited.

On A100-80G GPUs, supervised training took about 190 GPU-hours and the three preference rounds used another 115 for sampling, labeling and updates.